\documentclass[11pt]{article}

\usepackage[utf8]{inputenc}
\usepackage[T1]{fontenc}

\newcommand{\cmtitle}{\fontfamily{cmr}\selectfont\renewcommand{\bfdefault}{bx}}
\newcommand{\headingsans}{\fontfamily{Roboto-LF}\fontseries{b}\selectfont}
\usepackage[dvipsnames]{xcolor}
\definecolor{hunyuanblue}{HTML}{1E4A8F}
\definecolor{abstractbg}{HTML}{F0F7FC}
\definecolor{lightblue}{HTML}{F6FAFD}
\definecolor{headingblue}{HTML}{3568A8}

\usepackage{hunyuan}
\usepackage[figure,figure*]{hypcap}

\usepackage{amsmath}
\usepackage{amssymb}
\usepackage{booktabs}
\usepackage{array}
\usepackage{tabularx}
\usepackage{enumitem}
\usepackage{etoolbox}
\usepackage{microtype}
\usepackage{xspace}
\usepackage[most]{tcolorbox}
\usepackage{tikz}
\usetikzlibrary{arrows.meta,positioning,calc}
\usepackage{fancyhdr}
\usepackage[capitalize,noabbrev]{cleveref}
\usepackage{xurl}
\usepackage{listings}

\lstdefinestyle{prompt}{
  basicstyle=\ttfamily\scriptsize, breaklines=true, breakindent=0pt,
  columns=fullflexible, keepspaces=true, showstringspaces=false,
  frame=none, aboveskip=0pt, belowskip=0pt, xleftmargin=0pt,
  literate={"}{{\textquotedbl}}1
}
\definecolor{promptblue}{HTML}{2F6690}
\definecolor{promptback}{HTML}{F1F7FC}
\newtcolorbox{promptbox}[1]{
  enhanced, breakable,
  colback=promptback, colframe=promptblue, boxrule=0.8pt, arc=2pt,
  left=7pt, right=7pt, top=7pt, bottom=7pt,
  title={#1}, fonttitle=\bfseries, coltitle=white, colbacktitle=promptblue,
  before skip=8pt, after skip=8pt
}

\hypersetup{colorlinks=true, linkcolor=headingblue, citecolor=headingblue, urlcolor=headingblue}
\hypersetup{pdftitle={Web2LongTraj: Scaling Long-Horizon Agent Trajectories from Natural Web Corpora for Mid-Training}, pdfauthor={Weize Liu, Yunhao Wang, Zongxia Li, Chen Qian, Chengcheng Xu, Jiangtao Guan, Feng Zhang}, pdfkeywords={Web2LongTraj, AnchorStretch, ArtifactStitch, agent trajectories, web corpora, LLMs, mid-training, agentic LLMs, long-context learning, long-horizon agents, synthetic data}}

\makeatletter
\AtBeginEnvironment{table}{\setlength{\belowcaptionskip}{5pt}}
\long\def\@makecaption#1#2{
  \vskip\abovecaptionskip
  \sbox\@tempboxa{#1: #2}
  \ifdim \wd\@tempboxa >\hsize
    #1: #2\par
  \else
    \global\@minipagefalse
    \hb@xt@\hsize{\hfil\box\@tempboxa\hfil}
  \fi
  \vskip\belowcaptionskip}
\def\section{\@startsiction{section}{1}{\z@}{-0.24in}{0.10in}
             {\Large\headingsans\raggedright\color{headingblue}}}
\def\subsection{\@startsection{subsection}{2}{\z@}{-0.20in}{0.08in}
                {\large\headingsans\raggedright\color{headingblue}}}
\makeatother

\setlist[itemize]{leftmargin=1.35em,itemsep=0.2em,topsep=0.25em}
\setlist[enumerate]{leftmargin=1.55em,itemsep=0.2em,topsep=0.25em}

\fancypagestyle{plain}{\fancyhf{}\fancyfoot[C]{\thepage}}
\fancypagestyle{firststyle}{
  \fancyhf{}
  \fancyhead[L]{\IfFileExists{figs/hunyuan-logo.png}{\raisebox{-17mm}[0pt][0pt]{\includegraphics[height=10mm]{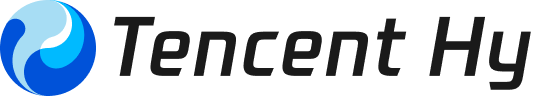}}}{}}
  \fancyfoot[C]{\thepage}
  
}

\newcommand{\method}{Web2LongTraj\xspace}
\newcommand{\astretch}{AnchorStretch\xspace}
\newcommand{\astitch}{ArtifactStitch\xspace}
\newcommand{\seedtraj}{SeedTraj\xspace}
\newcommand{\olmolong}{Olmo~3 long data\xspace}
\newcommand{\score}{\mathrm{ARS}}
\newcolumntype{Y}{>{\raggedright\arraybackslash}X}
\newcolumntype{B}{cc@{\enspace}c@{\hspace{0.35em}}c@{\hspace{0.35em}}c@{\qquad}ccc}

\begin{document}
\thispagestyle{firststyle}
\begingroup
\setlength{\topsep}{9pt}\setlength{\partopsep}{3pt}
\vspace*{0.25cm}
{\color{headingblue}\hrule height 0.6pt}
\vskip 6mm
{\centering\setlength{\parskip}{0pt}\cmtitle\LARGE\bfseries\color{black}
Web2LongTraj: Scaling Long-Horizon Agent Trajectories\\
from Natural Web Corpora for Mid-Training\par}
\vskip 6mm
{\color{headingblue}\hrule height 0.6pt}
\vskip 6mm

\begin{center}\cmtitle
\textbf{Weize Liu\textsuperscript{*},
Yunhao Wang\textsuperscript{*\textdagger},
Zongxia Li,
Chen Qian,\\
Chengcheng Xu,
Jiangtao Guan,
Feng Zhang\textsuperscript{\textdagger}}\\[4pt]
\textbf{Tencent Hy Team}
\end{center}
\endgroup

\begin{NoHyper}
\begingroup
\makeatletter
\renewcommand{\@makefnmark}{}
\renewcommand{\@makefntext}[1]{\noindent #1}
\footnotetext{\textsuperscript{*}Equal contribution.\hspace{1.5em}\textsuperscript{\textdagger}Corresponding authors.}
\makeatother
\endgroup
\end{NoHyper}

\begin{tcolorbox}[colframe=abstractbg, colback=abstractbg, boxrule=0pt, arc=2mm, enhanced, top=11pt, bottom=11pt, left=14pt, right=14pt, width=\textwidth]
Long-horizon agent trajectories are expensive to obtain because most existing pipelines synthesize them in manually engineered executable environments. We present \textbf{Web2LongTraj}, a corpus-first pipeline that mines natural web corpora for real multi-step problem-solving records and compiles them into source-grounded agent trajectories, with actions and outcomes constrained by the source and observations audited for machine-output form. Screening 317 million web records, Web2LongTraj first yields 1.15 million audited trajectories. We then propose two operators that expand short trajectories into long-horizon supervision along two axes: within-task dependency distance and multi-task composition. \textbf{AnchorStretch} extends dependency distances within a trajectory: it first identifies an early premise and a later step that depends on it, then inserts topically similar audited episodes between them. \textbf{ArtifactStitch} composes multi-task sessions by walking a graph that connects trajectories through shared artifacts and compatible working contexts. By expanding the 1.90B-token audited pool, the two operators generate 10.6B long-horizon trajectory tokens, more than a fivefold expansion without building new task environments. Mid-training Olmo-3-7B and Olmo-3-32B on Web2LongTraj yields consistent gains over equal-budget baselines on tool calling, multi-step interaction, long-horizon memory, and coding benchmarks under both Instruct and Think post-training recipes, while preserving general capabilities. On Olmo-3-7B, the full Web2LongTraj recipe improves all eight benchmarks by an average of 4.7 points under Instruct SFT and 9.9 points under Think SFT; its five-benchmark general-capability mean also increases by 0.4 and 3.3 points, respectively. These results establish corpus-first trajectory construction as a practical complement to environment-first synthesis for training long-horizon agents.
\par\medskip
\noindent
\textbf{Project page:}\enspace
\url{https://attention-is-all-i-need.github.io/Web2LongTraj/}\\[3pt]
\textbf{Contact:}\enspace
\href{mailto:weizeliu1115@gmail.com}{\texttt{weizeliu1115@gmail.com}},
\href{mailto:luciuswang@tencent.com}{\texttt{luciuswang@tencent.com}},
\href{mailto:jayzhang@tencent.com}{\texttt{jayzhang@tencent.com}}
\end{tcolorbox}

\section{Introduction}
\label{sec:intro}
Large language models (LLMs) are no longer expected to solve only short question-answering tasks. They are increasingly deployed as agents that assist humans with long-horizon tasks, such as debugging, web interaction, and multi-step software workflows. As sessions lengthen, early constraints can be forgotten, and assumptions from completed tasks can interfere with new requests. In these settings, success depends not only on reasoning ability, but also on maintaining context across long trajectories, recovering earlier decisions after many intermediate steps, and distinguishing among multiple related tasks within the same session \citep{bfcl,longmemeval,amabench}. As a result, long-context and long-horizon trajectory modeling have become central to improving agentic LLMs.

\begin{figure}[t]
  \centering
  \includegraphics[width=\linewidth]{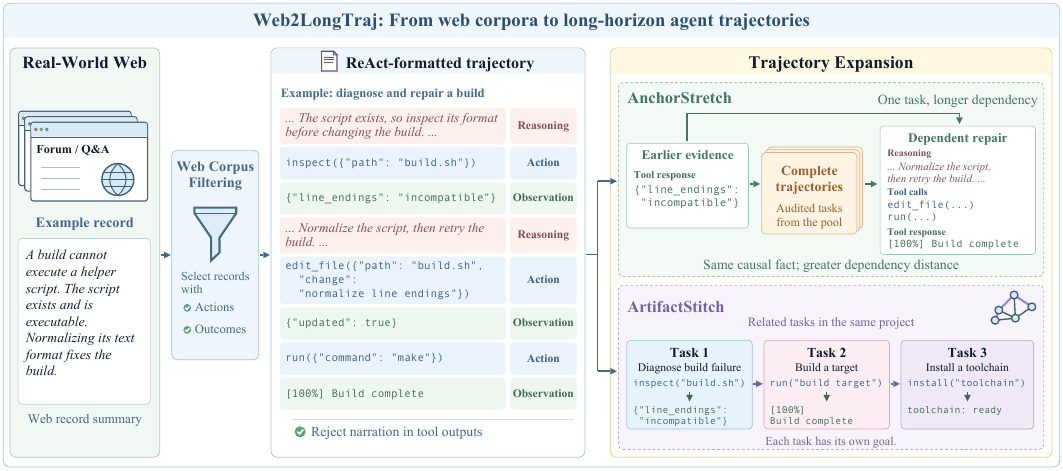}
  \caption{Overview of \method. Web records are reconstructed into audited short trajectories; \astretch separates a premise from its dependent continuation, while \astitch composes related trajectories into multi-task sessions. The example shown is simplified for illustration.}
  \label{fig:pipeline}
\end{figure}

A common approach to training such agents is to construct executable environments and synthesize trajectories within them \citep{toolbench,apigenmt,xu2026toucan}. While this paradigm provides controllable supervision, it is costly to build and difficult to scale. Each new domain often requires custom tools, environment design, and verification pipelines, making data generation expensive in both engineering effort and compute. Moreover, environment-based synthesis is naturally limited by the scope of the designed environment, which restricts the diversity of tasks, failure modes, and interaction patterns that the model can observe during training.

In fact, many natural web records already contain the implicit structure of agent interactions. Forum discussions, issue threads, notebooks, and execution logs often record a user posing a problem, actions being taken, outputs being observed, and the process being iteratively refined. Their coverage across domains provides a broad source of diverse tasks, tools, and failure modes. For records that document these interactions, the procedural content is already present; what is missing is the explicit agent form. We therefore present \textbf{Web2LongTraj}, a corpus-first pipeline that constructs source-grounded long-horizon agent trajectories from natural web records (\Cref{fig:pipeline}). In its first stage, Web2LongTraj screens 317 million records for documented multi-step problem-solving processes and reconstructs selected records into short ReAct-style trajectories with explicit reasoning, actions, and observations \citep{react}. This process yields 1.15 million audited short trajectories while keeping actions and observations faithful to the source evidence.

However, these trajectories mined from web corpora are typically short, averaging about 1.6K tokens. They capture individual tasks but provide limited supervision for recovering an earlier dependency after substantial intervening work or managing several related tasks in one session. In its second stage, Web2LongTraj introduces two expansion operators that grow these short episodes along the two axes on which real sessions become long.

\textbf{AnchorStretch} extends dependency distances within a trajectory. It models the case where a user returns to an earlier thread of work after a long detour, or a later review reveals an omission that requires revisiting an earlier decision. The operator first identifies an early premise and a later step that depends on it, with an independent reviewer checking that the continuation requires the earlier information. Drawing on long-context synthesis with retrieved distractors \citep{nextlong}, it then inserts complete, topically similar audited trajectories between the premise and its continuation. Their topical similarity creates semantic interference: the model cannot rely on a change of topic to locate the main trajectory and must correctly recover the early premise across the intervening long context.

\textbf{ArtifactStitch} composes multi-task sessions around shared artifacts. It models a user working through several related tasks within one project, where successive requests refer to overlapping files and tools while having distinct goals. ArtifactStitch builds a graph over the audited trajectories using shared artifacts, environment compatibility, and semantic relatedness, then walks the graph to compose sessions under a shared tool declaration. Because adjacent tasks share vocabulary and tools, the model must identify task boundaries from requests and interaction structure. It must keep completed goals separate from new requests while preserving shared context for the next task.

AnchorStretch and ArtifactStitch transform short mined trajectories into longer, more challenging sequences that better reflect real agent workloads. Together, they teach models to recover earlier information, decide when it applies, and reuse shared context without letting completed goals or task-specific assumptions interfere with new requests. Expanding the 1.90B-token audited pool produces 10.6B long-horizon trajectory tokens without new task environments.

We mid-train Olmo-3-7B and Olmo-3-32B \citep{olmo3} on Web2LongTraj with a standard next-token objective over all tokens to expose the base model to tool interactions and long-range dependencies before supervised fine-tuning (SFT). Across both model sizes and both Instruct and Think SFT, the full recipe consistently improves tool calling, multi-step interaction, long-horizon memory, and coding while preserving general capabilities. Under Instruct and Think SFT, respectively, the eight-benchmark average improves by $+4.7$ and $+9.9$ points on Olmo-3-7B and by $+3.4$ and $+5.8$ points on Olmo-3-32B.
Our main contributions are as follows:
\begin{itemize}
\item \textbf{A corpus-first trajectory construction pipeline.} Web2LongTraj converts natural web records into source-grounded ReAct interactions and audits observations for machine-output form.
\item \textbf{AnchorStretch and ArtifactStitch for richer long-horizon sessions.} We introduce two operators: AnchorStretch, which separates earlier premises from dependent continuations with complete, topically similar agent trajectories to extend dependency distances to 227K tokens; and ArtifactStitch, which uses graph-based composition over shared artifacts and compatible working contexts to produce 13,164 multi-task sessions under shared tool declarations.
\item \textbf{Controlled evidence for each design choice.} Equal-budget comparisons validate the gains across both model sizes and SFT settings, while ablations show that audited agent form, explicit dependencies, and shared working context each contribute.
\end{itemize}

\section{\method: From Web Records to Long-Horizon Trajectories}
\label{sec:method}

Let $\tau=(u,r_1,a_1,o_1,\ldots,r_T,a_T,o_T,y)$ denote an agent trajectory with user request $u$, reasoning $r_t$, action $a_t$, observation $o_t$, and final response $y$. \method builds the mid-training mixture in two stages (\Cref{fig:pipeline}): it first mines and compiles records into audited short trajectories, then expands them with \astretch and \astitch.

\subsection{Mining Short Trajectories from Web Corpora}
\label{sec:mining}

\begin{figure}[t]
  \centering
  \includegraphics[width=\linewidth]{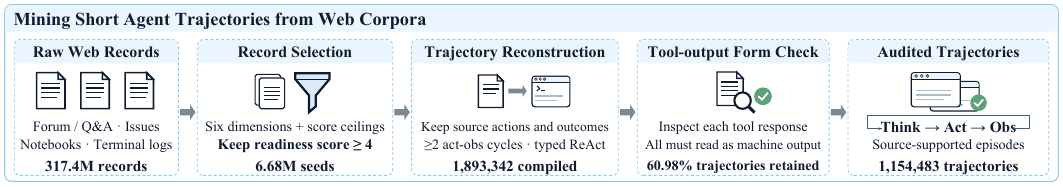}
  \caption{Construction of \seedtraj through readiness scoring, source-grounded multi-step reconstruction, and rejection of narrated observations.}
  \label{fig:filtering}
\end{figure}

A useful web record must contain both an action and its returned outcome. This structure is common in community discussions, where users often report commands together with their outputs. We process the crawl through three increasingly strict gates (\Cref{fig:filtering}).

\paragraph{Gate 1: is this record worth compiling?}
Knowledge quality alone does not imply agentic value. Qwen3.6-35B-A3B scores each record in $\{0,\ldots,5\}$ on six dimensions $\mathbf{s}(d)$: procedurality, actionability, observability, decision density, trajectory convertibility, and knowledge quality. The Agentic Readiness Score (ARS) combines these scores with a structural ceiling:
\begin{equation}
  \score(d) = \min\bigl\{\, A(\mathbf{s}(d)),\; C(d) \,\bigr\},
  \label{eq:ars}
\end{equation}
where $A$ is the level that the six dimension scores support, from 0 for unusable text to 5 for a process that also reports observed outcomes, logs, or error fixes, and $C(d)\in\{1,2,3,5\}$ is a structural ceiling imposed by the rubric's hard gates. The ceiling prevents high scores on other dimensions from compensating for structural defects; its complete rules are given in Appendix~\ref{app:corpus}. The model applies the rubric and returns $\score(d)$ in the same response. Records with $\score\geq4$ form the seed pool, corresponding to 2.1\% of 317.4M records. LLM rubric scoring is established for selecting pretraining data at web scale \citep{fineweb}. Appendix~\ref{app:prompt:ars} provides the full prompt.

\paragraph{Gate 2: is a trajectory really there?}
We represent each record using the ReAct protocol, which explicitly alternates reasoning, actions, and returned observations \citep{react}. For eligible records that already contain these elements, a GLM-5.2-FP8 compiler reconstructs them into a typed sequence of \texttt{think}, \texttt{action}, \texttt{observation}, \texttt{say}, and \texttt{final} steps, which Python renders into the training protocol. This stage retains 28.3\% of the seed pool, converting 6.68M seeds into 1,893,342 trajectories with averages of 1,657 tokens and 3.52 observations. Appendix~\ref{app:corpus} gives the schema inference and mechanical constraints, and Appendix~\ref{app:prompt:compile} provides the full prompt.

\paragraph{Gate 3: is every observation really machine output?}
The dangerous failure is a human summary dressed as a tool response. Source support alone does not guarantee valid observation form: human narration may accurately describe an outcome without being literal machine output. A GLM-5.2-FP8 judge sees the observation text alone and decides whether it reads as literal output from a shell, compiler, API, database or browser, and a trajectory is admitted only if every one of its observations passes. This decision has to be semantic rather than lexical. The judge marks 22.26\% of 6.67M observations as narrated. Because a single narrated observation rejects its whole trajectory, 39.02\% of trajectories are rejected, leaving 1,154,483 trajectories containing 1.90B tokens. We call this audited pool \textbf{\seedtraj}. It directly supplies the short-trajectory component of Stage~2 and serves as the source pool for \astretch and \astitch. Appendix~\ref{app:prompt:obs} provides the full prompt for this judge.

\subsection{\astretch: Stretching a Trajectory's Own Dependency}
\label{sec:longhorizon}

\begin{figure}[t]
  \centering
  \includegraphics[width=\linewidth]{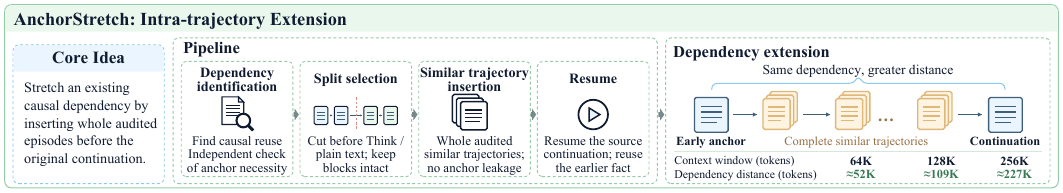}
  \caption{\astretch extends an existing dependency by inserting complete, audited, topically similar trajectories before its continuation. An independent review checks whether the continuation requires the earlier anchor.}
  \label{fig:sample}
\end{figure}

An admitted trajectory contains one task in about 1.6K tokens. \astretch converts it into long-horizon supervision by splitting the trajectory at an existing dependency and inserting complete hard-negative trajectories between the two parts. The dependency itself is unchanged; only its distance increases, from roughly 1.6K tokens to 52K, 109K, or 227K (\Cref{fig:sample}).

\paragraph{Split where the dependency is, not at a fixed length.}
Write an admitted trajectory as balanced blocks $b_1,\ldots,b_n$. We identify an early anchor $a$ and a later continuation beginning at $b_k$ whose reasoning depends on information established before $k$, giving $\tau=p\parallel s$ with $p=b_{1:k-1}$ and $s=b_{k:n}$. Both parts are copied byte for byte. The extraction model scores its proposed dependency, but admission is decided by an independent reviewer on its own scores rather than on this one; both are GLM-5.2-FP8 with separate prompts. The reviewer retains 23.2\% of candidates for which $s$ genuinely requires the anchor, cannot be answered from $s$ alone, and remains coherent after interruption, and every admitted split also passes mechanical integrity checks (Appendix~\ref{app:corpus}). This extractive construction introduces no new action, observation, or outcome. A complementary \emph{probe} construction appends a follow-up request requiring an early value from the source trajectory and is ablated separately (Appendix~\ref{app:certify}). Appendix~\ref{app:prompt:as} provides the four prompts used for split construction and review.

\paragraph{Stretch the distance with complete trajectories.}
For a main pair $(p,s)$, we sample $M$ distractor trajectories and construct
\begin{equation}
  x = h \parallel p \parallel \tau_1^{-}\parallel\cdots\parallel \tau_M^{-} \parallel c \parallel s ,
  \label{eq:render}
\end{equation}
where $h$ is the system and tool header and $c$ is a resume cue. Each distractor is a complete trajectory that passes the same observation audit as the main. The header declares every tool used anywhere in the sample; otherwise calls to undeclared tools would provide a trivial cue for locating distractors. We prefer topically similar distractors because unrelated trajectories create obvious topic boundaries, while similar trajectories create semantic interference and require the model to correctly recover the earlier premise from the intervening context.

We compare three retrieval policies: \textbf{random} sampling across tasks, \textbf{lexical} retrieval over shared task-signature tokens, taken from the first user request and the names of the called tools, using MinHash and locality-sensitive hashing \citep{minhash}, and \textbf{hybrid} retrieval that additionally uses nearest neighbours from Qwen3-Embedding-8B \citep{qwen3embedding}. Lexical retrieval is limited by the number of similar trajectories available in the corpus, so its share falls from 32.1\% at 64K to 15.3\% at 256K as more distractor slots are required, while semantic retrieval remains near 30\% at every length. This makes semantic retrieval important for maintaining similar distractors as the context grows. All other factors, including the main trajectory, anchor, continuation, cue, header, token budget, and seed, are held fixed across the three policies (\Cref{tab:lhstats} in Appendix~\ref{app:corpus}).

\paragraph{Check that the dependency is real.}
Long context alone does not guarantee that earlier information is necessary. For a candidate $(\pi,\sigma)$, where $\sigma$ is the later portion to be produced and $\pi$ is its required earlier context, let $V\in\{0,1\}$ indicate whether a GLM-5.2-FP8 grader judges $\sigma$ to be produced correctly. We measure
\begin{equation}
  \Delta = \mathbb{E}\bigl[V \mid \text{context contains } \pi\bigr] - \mathbb{E}\bigl[V \mid \pi \text{ removed}\bigr].
  \label{eq:delta}
\end{equation}
Each item is graded once with $\pi$ and once with $\pi$ removed. \astretch splits obtain $\Delta\approx+0.60$, meaning that removing the earlier premise reduces grader pass rate by about 60 percentage points on the same items. This test verifies that the constructed sample requires the long-range dependency rather than merely containing long or topically related context.

\subsection{\astitch: Composing Related Trajectories into Multi-Task Sessions}
\label{sec:graph}

Real agent sessions often contain several related tasks within the same project. A user may configure a service, diagnose why it fails, and then verify the fix while continuing to work with the same files, tools, and environment. \astitch constructs this type of multi-task supervision by combining mined trajectories that share a working context.

\begin{figure}[tbp]
  \centering
  \includegraphics[width=\linewidth]{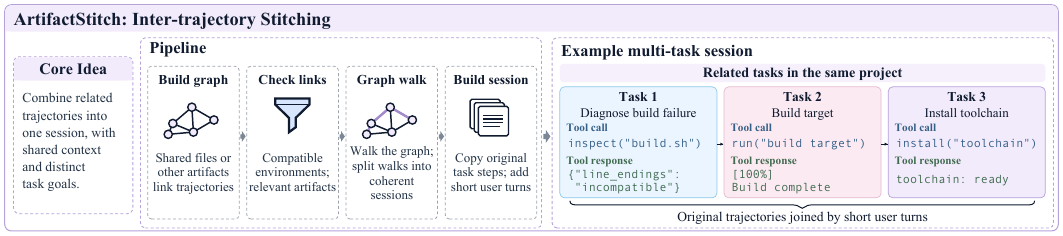}
  \caption{\astitch filters artifact-based candidate links by compatibility and semantic support, then converts bounded graph walks into multi-task sessions with preserved task bodies and a merged tool declaration. The example is schematic.}
  \label{fig:astitch}
\end{figure}

An \astitch sample (\Cref{fig:astitch}) concatenates several related trajectories under one tool declaration, with a short templated user turn between consecutive tasks. The trajectory bodies are copied byte for byte, and each session uses a merged declaration covering the tools used by all member trajectories. Because adjacent tasks share files, tools, and vocabulary while pursuing different goals, the model must distinguish task boundaries, preserve relevant shared context, and avoid carrying assumptions from a completed task into the next request.

\paragraph{The graph: finding trajectories from a shared working context.}
We construct a sparse graph over the admitted trajectories, where each node is a trajectory. For each artifact, namely a file name with its extension, we first identify trajectories that mention it and form candidate connections between those that could plausibly belong to the same working environment. We avoid connecting trajectories from incompatible environments, such as Windows and Linux or different software stacks, and reject session orderings with an implausible backward jump in the workflow; keyword rules assign these stack, operating-system, and workflow-phase tags. Because generic names such as \texttt{test.py} also appear in unrelated records, we keep an artifact only when the pairs it links are also embedding neighbors far more often than chance; for retained artifacts, they are at least 2{,}400 times as likely as random pairs to be neighbors (Appendix~\ref{app:graph}). We merge the retained connections into a sparse graph, take bounded walks over it, and split the walks into coherent sessions.

\astitch and \astretch enter the mixture as separate components. \astretch stretches a dependency within one task, whereas \astitch exposes the model to transitions between multiple related tasks in the same context.

\section{Experiments}
\label{sec:experiments}
\subsection{Setup}
\label{sec:exp:setup}
\paragraph{Model, objective, and budget.} We use Olmo~3 because it has a fully open-source training recipe, enabling controlled comparisons \citep{olmo3}. Most experiments continue from the Olmo-3-7B Stage~1 checkpoint, which is the checkpoint after pretraining, through Stage~2 and Stage~3 with next-token prediction and no loss masking, using a fixed 60B-token budget. Stage~2 trains on 40B tokens at a sequence length of 8,192: recipes that contain \seedtraj use 1.90B \seedtraj tokens and 38.10B official Olmo~3 Stage~2 tokens, while the \olmolong control uses 40B official tokens. Stage~3 trains on 20B tokens in three sub-stages with 64K, 128K, and 256K context windows and YaRN \citep{yarn}. Each sub-stage gives equal shares to long-context data and to short-context data, 10B tokens each over the three sub-stages; the short-context share is official Olmo~3 data unless a recipe below replaces part of it. We also add our data to the full 150B-token Olmo-3-7B recipe and evaluate it at larger scale with Olmo-3-32B.

\paragraph{Data recipes.} We use five recurring mid-training recipes. Because the released Olmo~3 models were trained with contexts up to 64K \citep{olmo3}, we construct the \textbf{\olmolong} control by sampling the official Dolma~3 Longmino mixture and packing token-matched controls at 64K, 128K, and 256K to match each sub-stage's training budget. \textbf{\seedtraj} replaces 1.90B official Stage~2 tokens with audited short trajectories; \textbf{\boldmath\seedtraj $+$ \astretch} additionally replaces the long-context data of all three Stage~3 sub-stages with dependency-stretched trajectories; \textbf{\boldmath\seedtraj $+$ \astitch} instead keeps \olmolong as the long-context data and adds graph-mined multi-task sessions to the 256K sub-stage, where they replace an equal amount of official short-context data; and \textbf{\method} combines all three components, so its Stage~3 contains no \olmolong. Unless stated otherwise, \astretch uses hybrid retrieval. Except in the additive experiment, each component replaces an equal number of official tokens in its own stage, while each controlled comparison keeps the checkpoint, training budget, and evaluation protocol fixed. Appendix~\ref{app:budget} gives the token composition of each recipe and the full training and packing details.

\paragraph{Post-training.} We evaluate each mid-trained checkpoint after both Instruct and Think supervised fine-tuning (SFT). Instruct SFT uses Olmo~3's released mixture \citep{olmo3}. Since the released Think SFT contains no agent trajectories, we use our standardized Think SFT with 10.0\% agentic trajectories and 90.0\% general reasoning data by unique trainable tokens. Within each setting, all configurations use identical SFT data and budgets, ensuring that performance differences arise only from the mid-training data recipe. Appendix~\ref{app:training} details sources, mixture weights, formatting, and training. Appendix~\ref{app:sft_vs_mid} compares placing \method in mid-training versus SFT.

\paragraph{Evaluation.} We evaluate data synthesized by our method on six agentic and two code benchmarks, plus five general-capability benchmarks. BFCL-V4 (BFCL; \citealp{bfcl}) measures tool selection and function calling. InterCode-Bash (IC-Bash; \citealp{intercode}) and $\tau^2$-bench \citep{tau2} test multi-step interaction with execution feedback or shared environment state. LongMemEval \citep{longmemeval} and AMA-Bench (AMA; \citealp{amabench}) measure recovery from long interaction histories, while CL-bench (CL; \citealp{clbench}) measures long-context task completion. MBPP$+$ \citep{evalplus} and BigCodeBench (BCB; \citealp{bigcodebench}) measure coding transfer. Absolute scores across Instruct and Think SFT are not directly comparable due to different post-training mixtures and training budgets. Appendix~\ref{app:eval} details benchmarks, metrics, decoding, judging, and decontamination.

\subsection{Main Results}
\label{sec:exp:main}
\Cref{tab:exp:main} compares the five recipes above on Olmo-3-7B at a fixed 60B-token budget. The design ablations are analyzed in \Cref{sec:exp:ablations}.

\begin{table}[ht]
\centering
\caption{Fixed-budget results for Olmo-3-7B (60B tokens) and Olmo-3-32B (40B tokens).}
\label{tab:exp:main}
\resizebox{\linewidth}{!}{\begin{tabular}{@{}lB@{}}
\toprule
\textbf{Data Recipe} & \textbf{BFCL} & \textbf{IC-Bash} & \textbf{\boldmath $\tau^2$-bench} & \textbf{LongMemEval} & \textbf{AMA} & \textbf{CL} & \textbf{\boldmath MBPP$+$} & \textbf{BCB} \\
\midrule
\multicolumn{9}{@{}l}{\textbf{Instruct SFT}} \\[2pt]
\multicolumn{9}{@{}l}{\textit{(a) Olmo-3-7B}} \\
\olmolong & 23.9 & 75.8 & 9.0 & 23.3 & 24.6 & 20.3 & 45.2 & 24.5 \\
\seedtraj & 25.4 & 77.6 & 10.8 & 28.2 & 25.2 & 22.0 & 47.1 & 25.4 \\
\seedtraj $+$ \astretch & 29.1 & 80.2 & 11.0 & 29.9 & 27.0 & 23.7 & 50.8 & 26.8 \\
\seedtraj $+$ \astitch & 25.9 & 79.5 & \textbf{12.9} & 30.1 & 26.8 & 22.1 & 49.7 & 26.3 \\
\method & \textbf{29.5} & \textbf{80.6} & 12.6 & \textbf{30.5} & \textbf{27.8} & \textbf{23.8} & \textbf{52.1} & \textbf{27.5} \\
\cmidrule[0.25pt]{1-9}
\multicolumn{9}{@{}l}{\textit{(b) Olmo-3-32B}} \\
\olmolong & 31.3 & 81.1 & 14.7 & 14.4 & 31.9 & 28.5 & 56.3 & 36.8 \\
\seedtraj & 31.7 & 81.7 & 14.0 & 19.6 & 32.9 & 28.4 & 55.8 & 37.0 \\
\seedtraj $+$ \astretch & 32.1 & 84.0 & 14.9 & 23.4 & 33.0 & 29.4 & 58.2 & \textbf{37.4} \\
\seedtraj $+$ \astitch & 32.7 & 83.2 & 14.2 & 25.4 & 32.0 & 29.4 & 56.9 & 36.1 \\
\method & \textbf{33.2} & \textbf{84.8} & \textbf{16.6} & \textbf{27.4} & \textbf{33.3} & \textbf{30.2} & \textbf{59.5} & 37.3 \\
\midrule
\multicolumn{9}{@{}l}{\textbf{Think SFT}} \\[2pt]
\multicolumn{9}{@{}l}{\textit{(a) Olmo-3-7B}} \\
\olmolong & 12.6 & 60.9 & 17.7 & 21.7 & 12.6 & 14.5 & 24.1 & 19.0 \\
\seedtraj & 23.0 & 68.9 & 19.7 & 26.5 & 16.6 & 15.8 & 33.3 & 21.2 \\
\seedtraj $+$ \astretch & 24.3 & 70.0 & 19.8 & 32.6 & 20.9 & 16.3 & \textbf{36.0} & 21.3 \\
\seedtraj $+$ \astitch & 23.4 & 69.0 & 24.0 & 26.1 & 19.0 & 15.6 & 35.4 & 21.3 \\
\method & \textbf{25.3} & \textbf{78.1} & \textbf{27.2} & \textbf{33.9} & \textbf{21.3} & \textbf{17.2} & \textbf{36.0} & \textbf{23.4} \\
\cmidrule[0.25pt]{1-9}
\multicolumn{9}{@{}l}{\textit{(b) Olmo-3-32B}} \\
\olmolong & 27.2 & 70.8 & 27.4 & 37.0 & 20.8 & 27.0 & 46.0 & 34.7 \\
\seedtraj & 28.4 & 77.4 & 28.1 & 28.2 & 20.8 & 27.4 & 51.3 & 36.1 \\
\seedtraj $+$ \astretch & 29.7 & 79.2 & 29.1 & \textbf{44.0} & 24.9 & 27.8 & 52.6 & \textbf{36.2} \\
\seedtraj $+$ \astitch & 29.6 & 75.4 & 28.8 & 38.0 & 25.0 & 26.6 & 51.1 & 34.6 \\
\method & \textbf{30.8} & \textbf{80.0} & \textbf{38.8} & 43.2 & \textbf{27.9} & \textbf{28.2} & \textbf{52.9} & 35.7 \\
\bottomrule
\end{tabular}}
\end{table}

The full \method recipe improves all eight benchmarks over \olmolong under both SFT settings, with average gains of $+4.7$ points under Instruct SFT and $+9.9$ under Think SFT. The component rows show that the two long-horizon operators are complementary: \astretch helps most on tool calling and long-history memory, including $+6.1$ over \seedtraj on LongMemEval under Think SFT, while \astitch helps most on the multi-turn tasks of $\tau^2$-bench. Among the five main recipes, the full recipe attains the best score, including one tie, in 15 of the 16 comparisons across the two SFT settings.

\begin{table}[htbp]
\centering
\caption{Additive comparison on Olmo-3-7B (150B vs.\ 162B tokens).}
\label{tab:exp:additive}
\resizebox{\linewidth}{!}{\begin{tabular}{@{}lB@{}}
\toprule
\textbf{Data Recipe} & \textbf{BFCL} & \textbf{IC-Bash} & \textbf{\boldmath $\tau^2$-bench} & \textbf{LongMemEval} & \textbf{AMA} & \textbf{CL} & \textbf{\boldmath MBPP$+$} & \textbf{BCB} \\
\midrule
\multicolumn{9}{@{}l}{\textbf{Instruct SFT}} \\
\olmolong{} (150B) & 27.1 & 77.0 & 12.1 & 25.6 & 26.3 & 23.4 & 50.8 & 26.1 \\
\olmolong{} (150B) $+$ \method (12B) & \textbf{29.1} & \textbf{80.3} & \textbf{12.4} & \textbf{28.0} & \textbf{30.5} & \textbf{24.2} & \textbf{53.7} & \textbf{32.6} \\
\midrule
\multicolumn{9}{@{}l}{\textbf{Think SFT}} \\
\olmolong{} (150B) & 23.6 & 75.0 & 19.6 & 26.6 & 12.2 & 16.0 & 40.2 & 16.1 \\
\olmolong{} (150B) $+$ \method (12B) & \textbf{24.8} & \textbf{77.1} & \textbf{22.3} & \textbf{33.3} & \textbf{17.3} & \textbf{16.1} & \textbf{41.5} & \textbf{20.9} \\
\bottomrule
\end{tabular}}
\end{table}

\Cref{tab:exp:additive} shows that the same conclusion holds in the additive setting: appending 12B tokens from our corpus to the complete 150B-token \olmolong recipe improves all eight benchmarks under both SFT settings. The benefit therefore does not rely on replacing control data; our corpus can also be added on top of it to further improve performance.

\paragraph{Comparison with environment-first agent trajectories.} Although \emph{TOUCAN $+$ Open-SWE-Traces} \citep{xu2026toucan,ahmad2026open} is a strong agentic baseline that outperforms some of our single-component ablations, the full \method pipeline achieves higher scores on nearly all benchmarks across both post-training recipes without requiring manually engineered task environments, MCP servers, or Docker sandboxes (\Cref{tab:exp:environment} in Appendix~\ref{app:environment}).

\subsection{\method Remains Effective as Model Size Scales}
\label{sec:exp:scale}

We repeat the five main recipes from \Cref{tab:exp:main} on Olmo-3-32B. All runs continue from the same Olmo-3-32B pretraining checkpoint, use the official Olmo-3-32B optimization hyperparameters \citep{olmo3}, and train on 20B tokens in Stage~2 and 20B in Stage~3. In recipes that contain \seedtraj, 0.95B of the 20B Stage~2 tokens are \seedtraj, the same share of Stage~2 as on Olmo-3-7B; Stage~3 uses the same data as on Olmo-3-7B, and \astretch uses the hybrid policy selected on Olmo-3-7B. The recipe names have the same meaning as in the Olmo-3-7B rows.

As \Cref{tab:exp:main} shows, on Olmo-3-32B the full \method recipe improves all eight benchmarks over \olmolong under both SFT settings, averaging $+3.4$ points under Instruct SFT and $+5.8$ under Think SFT. Together with the 7B results, these findings show that \method remains effective as model size scales.

\subsection{Design Ablations}
\label{sec:exp:ablations}

\begin{table}[ht]
\centering
\caption{Olmo-3-7B design ablations at a fixed 60B-token budget. Groups (a)--(c) compare each component with its variants. Bold marks the best score within each group and SFT setting.}
\label{tab:exp:ablations}
\resizebox{\linewidth}{!}{\begin{tabular}{@{}lB@{}}
\toprule
\textbf{Data Recipe} & \textbf{BFCL} & \textbf{IC-Bash} & \textbf{\boldmath $\tau^2$-bench} & \textbf{LongMemEval} & \textbf{AMA} & \textbf{CL} & \textbf{\boldmath MBPP$+$} & \textbf{BCB} \\
\midrule
\multicolumn{9}{@{}l}{\textbf{Instruct SFT}} \\[2pt]
\multicolumn{9}{@{}l}{\textit{(a) \seedtraj: agent form and observation audit}} \\
\seedtraj & \textbf{25.4} & \textbf{77.6} & \textbf{10.8} & \textbf{28.2} & \textbf{25.2} & \textbf{22.0} & \textbf{47.1} & \textbf{25.4} \\
\quad raw web data instead of trajectories & 24.4 & 77.4 & 9.7 & 22.6 & 21.8 & 21.6 & 46.0 & 25.2 \\
\quad w/o observation audit & 24.0 & 76.2 & 9.4 & 20.8 & 24.9 & 20.1 & 46.3 & 24.5 \\
\cmidrule[0.25pt]{1-9}
\multicolumn{9}{@{}l}{\textit{(b) \astretch: trajectory splitting and distractor selection}} \\
\seedtraj $+$ \astretch & \textbf{29.1} & \textbf{80.2} & \textbf{11.0} & \textbf{29.9} & \textbf{27.0} & \textbf{23.7} & \textbf{50.8} & 26.8 \\
\quad w/o dependency split & 27.6 & 78.9 & 10.4 & 20.1 & 25.6 & 21.7 & 49.5 & 25.2 \\
\quad random instead of hybrid retrieval & 27.1 & 77.0 & 10.8 & 24.9 & 25.2 & 21.7 & 49.7 & 25.2 \\
\quad lexical instead of hybrid retrieval & 27.2 & 78.0 & 10.3 & 20.8 & 24.9 & 21.6 & 47.1 & \textbf{27.5} \\
\cmidrule[0.25pt]{1-9}
\multicolumn{9}{@{}l}{\textit{(c) \astitch: graph-based session composition}} \\
\seedtraj $+$ \astitch & \textbf{25.9} & \textbf{79.5} & \textbf{12.9} & \textbf{30.1} & \textbf{26.8} & 22.1 & \textbf{49.7} & \textbf{26.3} \\
\quad random grouping instead of graph walks & 24.8 & 77.3 & 12.6 & 24.4 & 26.2 & \textbf{22.6} & 48.9 & 25.1 \\
\midrule
\multicolumn{9}{@{}l}{\textbf{Think SFT}} \\[2pt]
\multicolumn{9}{@{}l}{\textit{(a) \seedtraj: agent form and observation audit}} \\
\seedtraj & \textbf{23.0} & \textbf{68.9} & \textbf{19.7} & \textbf{26.5} & \textbf{16.6} & \textbf{15.8} & \textbf{33.3} & \textbf{21.2} \\
\quad raw web data instead of trajectories & 21.2 & 67.6 & 17.4 & 24.3 & 14.7 & 15.3 & 30.7 & 20.3 \\
\quad w/o observation audit & 20.6 & 63.5 & 16.9 & 24.0 & 15.2 & 14.6 & 31.7 & 20.0 \\
\cmidrule[0.25pt]{1-9}
\multicolumn{9}{@{}l}{\textit{(b) \astretch: trajectory splitting and distractor selection}} \\
\seedtraj $+$ \astretch & \textbf{24.3} & \textbf{70.0} & 19.8 & \textbf{32.6} & 20.9 & \textbf{16.3} & \textbf{36.0} & \textbf{21.3} \\
\quad w/o dependency split & 23.2 & 67.3 & \textbf{21.0} & 24.5 & 19.0 & 14.3 & 31.5 & 20.9 \\
\quad random instead of hybrid retrieval & 21.6 & 68.5 & 19.4 & 26.8 & 16.6 & 15.6 & 30.2 & 20.0 \\
\quad lexical instead of hybrid retrieval & 23.6 & 69.0 & 18.7 & 28.6 & \textbf{24.0} & 14.6 & 31.7 & 20.4 \\
\cmidrule[0.25pt]{1-9}
\multicolumn{9}{@{}l}{\textit{(c) \astitch: graph-based session composition}} \\
\seedtraj $+$ \astitch & 23.4 & \textbf{69.0} & \textbf{24.0} & 26.1 & \textbf{19.0} & \textbf{15.6} & \textbf{35.4} & \textbf{21.3} \\
\quad random grouping instead of graph walks & \textbf{24.1} & 60.2 & 21.2 & \textbf{27.1} & 17.2 & 15.1 & 31.7 & 20.2 \\
\bottomrule
\end{tabular}}
\end{table}

\paragraph{Audited agent form improves supervision.} The two variants of \seedtraj in \Cref{tab:exp:ablations}, group~(a), test the contributions of agent form and observation auditing. Both use the same token count as \seedtraj, and Stage~3 uses \olmolong throughout. The \emph{raw web data} row uses the same source records as \seedtraj and keeps the source text unchanged, while the \emph{w/o observation audit} row samples, at the same token budget, from a trajectory pool that has not undergone observation auditing; \seedtraj applies both compilation and auditing. Agent form with audited observations turns web content into effective supervision. \seedtraj outperforms raw web data on all eight benchmarks under both SFT settings. The observation audit is key: it improves every benchmark over un-audited trajectories.

\paragraph{Dependency stretching and hybrid retrieval improve long-horizon supervision.}
We isolate two properties of \astretch using the variants of \seedtraj $+$ \astretch in \Cref{tab:exp:ablations}, group~(b). The \emph{w/o dependency split} row uses the same member trajectories in the same order but concatenates them as complete episodes, whereas \seedtraj $+$ \astretch inserts the same intervening episodes between an anchor and its dependent continuation. The two retrieval rows keep the split fixed and change only the retrieval policy from hybrid to random or lexical. Long context helps when it carries a dependency across the intervening episodes. Splitting at the dependency raises LongMemEval by 9.8 points under Instruct SFT and 8.1 under Think SFT, whereas the unsplit sequences score below the \seedtraj control on this benchmark. Hybrid retrieval, which keeps distractors topically similar as the context grows, is the best of the three retrieval policies on seven of eight benchmarks under each SFT setting and outperforms random distractors on all eight. Dependency admission matters as well: admitting splits through an independent reviewer instead of the construction model's own score improves all eight benchmarks under both SFT settings (Appendix~\ref{app:certify}).

\paragraph{Graph-based session composition improves multi-task supervision.} The \emph{random grouping} row in \Cref{tab:exp:ablations}, group~(c), tests whether graph-based session composition provides gains beyond multi-task formatting alone. It packs randomly grouped trajectories into sessions of the same size and places them in the 256K sub-stage in place of the graph-linked sessions, so the comparison tests graph-based grouping against random grouping while holding the multi-task format fixed. Graph-linked sessions outperform randomly composed sessions on IC-Bash, $\tau^2$-bench, AMA, MBPP$+$, and BCB under both SFT settings, showing the value of graph-based grouping through shared artifacts and working context.

\subsection{\astretch Remains Effective as Context Length Scales}
\label{sec:exp:window}

\begin{figure}[ht]
  \centering
  \includegraphics[width=\linewidth]{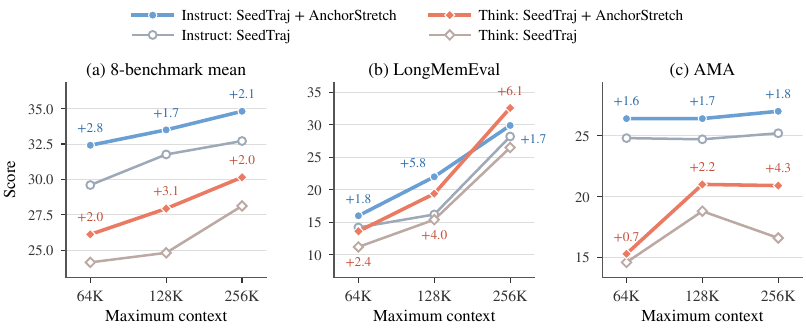}
  \caption{Context-length scaling for \astretch. Labels show gains over token-matched \seedtraj controls; windows are cumulative and budgets differ across windows. \Cref{tab:exp:window} in Appendix~\ref{app:window} reports all metrics.}
  \label{fig:window}
\end{figure}

To evaluate context-length scaling, we extend the Stage~3 context window cumulatively from 64K to 128K and 256K. Because adding a sub-stage also adds training tokens, scores cannot be compared directly across window sizes. At each maximum window, we therefore compare the \seedtraj $+$ \astretch recipe against a \seedtraj control trained for exactly the same number of tokens. We measure the gain from \astretch over this control at each context length (\Cref{fig:window}).

As \Cref{tab:exp:window} in Appendix~\ref{app:window} shows, the \seedtraj $+$ \astretch recipe outperforms its token-matched \seedtraj control on every benchmark at 64K, 128K, and 256K under both SFT settings. Under Think SFT, the advantage on LongMemEval widens from $+2.4$ points at 64K to $+4.0$ at 128K and $+6.1$ at 256K, while the advantage on AMA grows from $+0.7$ to $+2.2$ and $+4.3$ points. These results show that \astretch remains effective as context length scales from 64K to 256K, with widening gains on LongMemEval and AMA under Think SFT.

\subsection{\method Preserves General Capabilities}
\label{sec:exp:general}

We test whether the agentic gains trade off general knowledge, reasoning, or instruction following. MMLU measures broad academic knowledge \citep{mmlu}; MMLU-Pro and GPQA-Diamond stress harder reasoning and specialized scientific knowledge \citep{mmlupro,gpqa}; BIG-Bench Hard (BBH) contains challenging BIG-Bench tasks that require multi-step reasoning \citep{bbh}; and IFEval measures compliance with verifiable instructions \citep{ifeval}. We evaluate the five fixed-budget recipes from \Cref{tab:exp:main} under both SFT settings.

\begin{table}[htb]
\centering
\setlength{\abovecaptionskip}{0pt}
\caption{General-capability results for the five fixed-budget Olmo-3-7B recipes. Each SFT block uses the same checkpoint, 60B-token budget, and post-training recipe.}
\label{tab:exp:general}
\newcommand{\generalMetrics}{\textbf{MMLU} & \shortstack{\textbf{MMLU-}\\\textbf{Pro}} &
  \shortstack{\textbf{GPQA-}\\\textbf{Diamond}} & \textbf{BBH} & \textbf{IFEval}}
\resizebox{\linewidth}{!}{\begin{tabular}{@{}l*{5}{c}@{\hspace{10pt}}*{5}{c}@{}}
\toprule
& \multicolumn{5}{c}{\textbf{Instruct SFT}} & \multicolumn{5}{c}{\textbf{Think SFT}} \\
\cmidrule(r){2-6}\cmidrule(l){7-11}
\textbf{Data Recipe} & \generalMetrics & \generalMetrics \\
\midrule
\olmolong & \textbf{59.7} & 31.7 & 30.3 & 41.6 & 80.4
          & 68.5 & 46.3 & 26.8 & 54.2 & 64.7 \\
\seedtraj & 59.4 & 31.4 & 29.3 & 42.1 & 80.4
          & 68.7 & 46.9 & 25.3 & 61.3 & 61.9 \\
\seedtraj $+$ \astretch & 59.1 & 31.5 & \textbf{33.3} & 43.6 & \textbf{81.0}
                        & 68.8 & 45.5 & \textbf{30.8} & 59.0 & \textbf{67.5} \\
\seedtraj $+$ \astitch & 59.0 & \textbf{32.5} & 28.3 & 42.2 & 79.1
                       & 68.4 & \textbf{47.2} & 24.7 & 57.2 & 64.3 \\
\method & 58.8 & 32.1 & 30.8 & \textbf{43.8} & 80.0
        & \textbf{69.0} & 47.0 & 30.3 & \textbf{63.5} & 67.3 \\
\bottomrule
\end{tabular}}
\end{table}

Compared with \olmolong, \method raises the five-benchmark mean by $+0.4$ points under Instruct SFT and $+3.3$ under Think SFT (\Cref{tab:exp:general}). Under Think SFT, \method improves all five scores over \olmolong, including $+9.3$ on BBH and $+3.5$ on GPQA-Diamond. Under Instruct SFT, it improves MMLU-Pro, GPQA-Diamond, and BBH and stays within one point of \olmolong on MMLU and IFEval. Replacing matched subsets of \olmolong with our data preserves knowledge and instruction following while improving multi-step reasoning.

\begingroup
\setlength{\textfloatsep}{15.7pt}
\setlength{\parskip}{0pt}
\section{Related Work}
\label{sec:related}
\vspace{-3pt}

\paragraph{Agent trajectory construction.}
Most tool-use datasets are built around predefined interfaces or executable environments. ToolLLM constructs function-calling supervision from large API collections \citep{toolbench}; APIGen-MT generates task blueprints and simulates multi-turn interaction over executable APIs \citep{apigenmt}; TOUCAN derives tool-use data from MCP servers \citep{xu2026toucan}; and Magnet represents multi-tool workflows as graph-structured function paths before converting them into dialogues \citep{magnet}. Some work connects natural documents to agent behavior: AgentInstruct conditions agentic flows on raw documents \citep{agentinstruct}, while AgentTrek replays web tutorials in GUI environments so that the described actions are executed \citep{agenttrek}. MidTool and GEM are the closest works that derive agentic supervision from natural documents. MidTool augments web, PDF, and code with teacher-generated trajectories and also synthesizes trajectories from APIs and MCP skills \citep{midtool}, while GEM extracts workflows from text, synthesizes document-specific tools, and generates complete dialogues with simulated tool responses \citep{gem}. In contrast, we reconstruct records that already contain action--outcome evidence into source-grounded trajectories, then focus on expanding these short episodes into long-horizon supervision with delayed dependencies and multi-task structure.

\paragraph{Agentic training before post-training.} GLM-4.5 injects synthetic tool trajectories during long-context mid-training \citep{glm45}; daVinci-Dev builds agent-native software-engineering mid-training data with executable environments \citep{davincidev}; Qwen-AgentWorld trains language world models under a continual-pretraining objective \citep{qwenagentworld}.  These establish that agent behavior can be front-loaded.

\paragraph{Long-context and long-horizon data construction.}
NExtLong inserts retrieved hard negatives between dependent document spans \citep{nextlong}, while ACC constructs long-context agentic supervision from observations produced by environment rollouts \citep{acc}. In contrast, \astretch identifies an early premise and a later continuation in the same audited trajectory whose decision genuinely depends on that premise, and then increases their separation with complete, topically related agent episodes; \astitch addresses the complementary problem of constructing coherent multi-task sessions from related source-grounded trajectories.

\section{Conclusion}
\label{sec:conclusion}
We present \method, a corpus-first alternative to environment-built agent data. From 317 million web records, it reconstructs 1.15 million audited, source-grounded trajectories and scales them into 10.6B long-horizon trajectory tokens with \astretch, which extends within-task dependencies, and \astitch, which composes related tasks through shared artifacts. Mid-training on these data improves the eight-benchmark average by 4.7 points under Instruct SFT and 9.9 points under Think SFT on Olmo-3-7B, and by 3.4 and 5.8 points on Olmo-3-32B, while preserving general capabilities. These results show that natural web corpora can provide scalable long-horizon agent supervision without constructing new task environments.

\clearpage
\endgroup

\bibliography{refs}

\clearpage
\appendix
\crefalias{section}{appendix}
\crefalias{subsection}{appendix}

\section{Corpus and Compilation Details}
\label{app:corpus}

Part of the pool we score had already passed a round of data-quality pre-filtering. Agentic scores across that same set still spread over the full range from 0 to 5. This shows that agentic value is a separate signal: a document can be authoritative, well written and reusable, and still teach nothing about how to act.

The dimension means on that set make the point concrete. Procedurality averages 2.78 and knowledge quality 3.93, while observability averages 1.65 and decision density 1.55. The text is reliable and often lists steps; what it does not contain is the observe-and-decide structure that agent training needs, which is why records of that kind feed the rubric but not the compiler.

Compilation yield follows the same logic. Under a prompt that requires every observation to be literal machine output, records built around code and error messages yield several times more than discussion or purely factual answers, because only the former quote what a program returned. The prompt shapes how a model reads its input \citep{han2026read} and matters as much here as the source. A prompt that transcribes the record word for word, instead of reconstructing the episode, produces trajectories 2.4 times shorter whose observations are usually a human sentence such as ``it worked''.

\paragraph{Readiness-score ceilings.} The structural ceiling is
\begin{itemize}
\item \textbf{1} for unreadable or unsafe text, text that is mostly advertising or metadata, and breaking news;
\item \textbf{2} for encyclopedic statements and paper abstracts without method;
\item \textbf{3} for patent or standard abstracts that list only scope or claims and for API references that list only parameters; and
\item \textbf{5}, that is no ceiling, otherwise.
\end{itemize}

\paragraph{Compilation constraints.} Tool schemas are inferred from observed calls, and a parameter is marked required only when every call includes it.
\begin{itemize}
\item Every concrete outcome must be supported by the source;
\item social replies and unsupported success claims cannot become observations;
\item each trajectory must contain at least two actions and two observations with well-formed tags; and
\item any violation causes rejection rather than repair.
\end{itemize}

\paragraph{Scoring and auditing at scale.} The final ARS correlates with the dimension mean at 0.911, and rule violations occur on at most 0.03\% of records, so the ceiling fires on structural defects rather than on ordinary variation. In the observation audit, provenance is measured but is not an admission threshold: we record character $n$-gram coverage of every observation against its source, because a source-conditioned reconstruction of a real command output is acceptable whereas a verbatim human sentence is not. An invented confirmation such as ``Measure `X' created successfully'' is indistinguishable from real output by surface pattern, while genuine \texttt{polars} tables and Gradle logs are easily mistaken for prose by a pattern matcher. A deterministic rule baseline is retained as a reproducible control and agrees with the judge on 80.04\% of observations.

\paragraph{\astretch admission checks.} Every admitted split must pass four mechanical checks:
\begin{itemize}
\item $p\parallel s$ must exactly reconstruct the original body,
\item the anchor must occur exactly once without leaking into distractors or the resume cue,
\item the anchor must appear within the first 75\% of the source, and
\item $s$ must form a complete reasoning and action unit.
\end{itemize}

\paragraph{\astretch controls.} For each (main, variant, length) tuple, the three retrieval policies share the main, the anchor, the continuation, the resume cue, the tool header, the token budget and the random seed, so that the distractor policy is the only difference between them. Where lexical retrieval finds no eligible neighbour, the lexical variant uses the exact random distractors, so the treatment is applied only where it is supported. Resume cues are randomized over four strengths, explicit, referential, minimal and none, at 25\% each, so that no single phrase becomes a retrieval trigger.

Lexical retrieval represents each trajectory by its task signature: the first user request, truncated to 1,800 characters, together with the names of up to 24 tools the trajectory calls. The signature is tokenized into lowercase words, character bigrams for CJK text, and tool-name tokens; answers and observations never enter it. A distractor is additionally excluded when it duplicates the main record, repeats a body or signature hash, or contains the anchor.

\begin{table}[ht]
\centering
\caption{\astretch statistics per retrieval variant. A sample is one dependency-stretched sequence, and dependency distance is the token distance from the anchor to the continuation.}
\label{tab:lhstats}
\resizebox{\linewidth}{!}{\begin{tabular}{lrrrrr}
\toprule
\textbf{Window} & \textbf{Samples} & \textbf{Tokens/sample} & \textbf{Dependency distance} & \textbf{Distractors/sample} & \textbf{Tokens} \\
\midrule
64K & 68,494 & 53,540 & 51,944 & 32.8 & 3.67B \\
128K & 28,433 & 110,675 & 109,059 & 68.8 & 3.15B \\
256K & 16,079 & 228,450 & 226,826 & 143.0 & 3.67B \\
\midrule
Total & 113,006 & & & & 10.5B \\
\bottomrule
\end{tabular}}
\par\medskip
\begin{minipage}{\linewidth}
The main trajectories, anchors, and continuations are identical across the three variants by construction, while the distractors differ; after exact tokenization we remove the union of overlength samples across variants so that the variants stay aligned, and never truncate a retained sample.
\par\smallskip
Counts describe the generated pool of each retrieval variant (the main recipe uses the hybrid variant); training draws samples in a fixed order until each sub-stage's block budget is filled (Appendix~\ref{app:training}).
\end{minipage}
\end{table}

\section{Dependency Admission Ablation}
\label{app:certify}

Each \astretch split comes from one of the two branches of \Cref{sec:longhorizon}. The \emph{existing-dependency} branch extracts an anchor and continuation already present in the trajectory; the \emph{planted-probe} branch appends a follow-up task that requires an earlier fact. Both branches always pass the same mechanical gates. \Cref{tab:exp:certify} varies only the final admission rule: \emph{Self-scored} trusts the construction model's score, whereas \emph{Reviewed} uses a separate review call that does not see that score. To avoid compensating for stricter review by repeating fewer surviving trajectories, which would make the comparison unfair, every configuration is capped at 1B \astretch tokens in each Stage~3 sub-stage.

\begin{table}[ht]
\centering
\caption{Dependency-admission ablation. Each branch uses either the construction model's own score (Self-scored) or an independent reviewer (Reviewed). All rows use \seedtraj in Stage~2, hybrid retrieval, and 1B \astretch tokens per Stage~3 sub-stage.}
\label{tab:exp:certify}
\resizebox{\textwidth}{!}{\begin{tabular}{llB}
\toprule
\textbf{Existing dependency} & \textbf{Planted probe} & \textbf{BFCL} & \textbf{IC-Bash} & \textbf{\boldmath $\tau^2$-bench} & \textbf{LongMemEval} & \textbf{AMA} & \textbf{CL} & \textbf{\boldmath MBPP$+$} & \textbf{BCB} \\
\midrule
\multicolumn{10}{l}{\textbf{Instruct SFT}} \\
Self-scored & Self-scored & 26.6 & 77.1 & 10.6 & 25.2 & 27.5 & 22.7 & 47.6 & 25.1 \\
Reviewed & Self-scored & 29.5 & 76.9 & 11.3 & 26.0 & 26.4 & 21.9 & 52.1 & 26.5 \\
Self-scored & Reviewed & 26.8 & \textbf{79.3} & 10.8 & 26.0 & 26.6 & \textbf{23.1} & 51.1 & \textbf{28.3} \\
Reviewed & Reviewed & \textbf{29.6} & 78.7 & \textbf{12.2} & \textbf{27.0} & \textbf{27.8} & \textbf{23.1} & \textbf{53.4} & 26.8 \\
\midrule
\multicolumn{10}{l}{\textbf{Think SFT}} \\
Self-scored & Self-scored & 22.7 & 66.6 & 18.6 & 23.2 & 23.2 & 15.6 & 36.0 & 23.1 \\
Reviewed & Self-scored & 23.8 & 68.3 & 20.8 & 25.2 & 20.4 & 15.0 & 34.7 & 23.2 \\
Self-scored & Reviewed & \textbf{24.1} & 70.8 & 19.1 & 25.0 & 20.6 & 14.9 & 31.0 & 20.5 \\
Reviewed & Reviewed & 23.9 & \textbf{76.5} & \textbf{21.0} & \textbf{29.0} & \textbf{24.1} & \textbf{15.9} & \textbf{36.8} & \textbf{23.6} \\
\bottomrule
\end{tabular}}
\end{table}

Independent review produces better supervision. Reviewing both existing dependencies and planted probes improves every benchmark over self-scoring alone under both SFT settings. This confirms that dependency verification materially improves the training signal.

\section{Graph Construction}
\label{app:graph}

\paragraph{Artifacts and environment tags.} Artifacts are file names with their extensions, matched by basename. Stack, operating system, and workflow phase are assigned by conservative keyword rules, and a tag stays unknown when no rule fires. The stack (13 categories, such as Python, Java, Node.js, and shell) and the operating system (Windows, macOS, or Linux) are read from the trajectory body; the phase is read from the first user request and ordered as setup, configure, implement, debug, test, deploy, and operate. A directed candidate edge runs from a trajectory that creates or modifies an artifact to one that reads or modifies it. The edge requires the same stack and no operating-system conflict, with unknown tags compatible with any value, and the phase of its target may precede that of its source by at most one step.

\paragraph{Edge corroboration.} Let $N_k(v)$ be the $k=30$ nearest neighbors of node $v$ under Qwen3-Embedding-8B \citep{qwen3embedding}, and define $c(u,v)=\mathbf{1}[v\in N_k(u) \lor u\in N_k(v)]$, so that a pair counts as neighbors when either node is among the other's $k$ nearest neighbors. For an artifact $a$ inducing candidate edge set $E_a$, the per-artifact hit rate and its enrichment over chance are
\begin{equation}
  h(a) = \frac{1}{|E_a|}\sum_{(u,v)\in E_a} c(u,v),
  \qquad
  \lambda(a) = \frac{h(a)}{2k/N},
  \label{eq:enrichment}
\end{equation}
where $N=1{,}154{,}483$ is the pool size. The neighbor relation contains at most $kN$ of the $N(N-1)/2$ unordered pairs, so under independence between artifact sharing and embedding geometry a random pair satisfies $c$ with probability at most $2k/N \approx 5.2\times10^{-5}$, and $\lambda(a)$ is therefore a conservative estimate of the enrichment. We retain an artifact when $h(a)\ge 0.10$ and $|E_a|\ge m$ with $m=5$. Measured hit rates on retained edge sets fall between 12.7\% and 15.3\%, hence $\lambda$ lies between about 2{,}400 and 2{,}900. Artifact sharing on its own is a weak and partly spurious signal; \Cref{eq:enrichment} is what separates a genuinely shared project file from a common placeholder such as \texttt{config.json}. Here $\lambda(a)$ acts strictly as an artifact-level specificity filter and should not be interpreted as an edge correctness rate. To measure edge quality directly, we ran an independent blind audit with \texttt{gpt-6.1-sol} on 2,000 sampled sessions against a matched \texttt{Semantic-Neighbor-Only} baseline built on the same Qwen3-Embedding-8B ($k=30$) graph without requiring shared filenames. \astitch reaches an 89.8\% edge-level shared working-context correctness rate compared to 80.2\% for \texttt{Semantic-Neighbor-Only} ($+9.6$ percentage points), while reducing cross-task hard state contradictions from 20.9\% to 11.3\%. The resulting graph yields 13,164 multi-task sessions containing 107.9M tokens, with 5.1 tasks per session on average.

\paragraph{The session declaration.} We merge per-trajectory schemas by taking the union of parameter names and the intersection of required parameter names, so that the calls already present in the session remain well-formed under the session header.

\section{Training Details}
\label{app:training}

\paragraph{Models and budgets.} We use Olmo~3 because it provides a fully open training recipe with publicly released data, code, and checkpoints, enabling controlled comparisons \citep{olmo3}. Most controlled experiments begin from the Olmo-3-7B Stage~1 checkpoint, which is the checkpoint after pretraining. We then reproduce Stage~2 and Stage~3 while changing only the training data specified by each comparison. Mid-training uses next-token prediction over all tokens. Throughout the paper, K, M, and B abbreviate thousand, million, and billion. Stage~2 contains 40B tokens at sequence length 8,192: recipes that contain \seedtraj use 1.90B \seedtraj tokens and 38.10B official tokens, while the \olmolong control uses 40B official tokens. Stage~3 contains 20B tokens in 64K, 128K, and 256K sub-stages, which use YaRN factors 8, 16, and 32 relative to the 8,192-token pretraining window \citep{yarn}. Each sub-stage gives equal shares to two kinds of data: long-context data, whose sequences approach the length of the context window, and short-context data, ordinary shorter documents taken from the official Olmo~3 data unless a recipe replaces part of them; over the three sub-stages, each share holds 10B tokens. As in the Olmo~3 long-context recipe \citep{olmo3}, the short-context data helps preserve short-context ability while the context window grows. Because the released Olmo~3 models were trained only up to 64K contexts, we sample Dolma~3 Longmino documents and pack token-matched 64K, 128K, and 256K controls; throughout the paper, these controls are called \olmolong. In fixed-budget comparisons, \seedtraj replaces official Stage~2 tokens, \astretch replaces \olmolong as the long-context data, and \astitch replaces 0.11B of the official short-context data in the 256K sub-stage, so every sub-stage keeps its token count. The five fixed-budget recipes sum to 60B tokens; each sum lists Stage~2 first and Stage~3 second:
\phantomsection\label{app:budget}
\begin{flalign*}
&\text{\textbf{\olmolong}} &&\notag\\
&60\text{B} = 40.00\text{B official Stage~2 data} &&\notag\\
&\hphantom{60\text{B} = }\:+\:10.00\text{B \olmolong} + 10.00\text{B official short-context data} &&\notag
\end{flalign*}
\begin{flalign*}
&\text{\textbf{\seedtraj}} &&\notag\\
&60\text{B} = 1.90\text{B \seedtraj} + 38.10\text{B official Stage~2 data} &&\notag\\
&\hphantom{60\text{B} = }\:+\:10.00\text{B \olmolong} + 10.00\text{B official short-context data} &&\notag
\end{flalign*}
\begin{flalign*}
&\text{\textbf{\seedtraj{} $+$ \astretch}} &&\notag\\
&60\text{B} = 1.90\text{B \seedtraj} + 38.10\text{B official Stage~2 data} &&\notag\\
&\hphantom{60\text{B} = }\:+\:10.00\text{B \astretch blocks} + 10.00\text{B official short-context data} &&\notag
\end{flalign*}
\begin{flalign*}
&\text{\textbf{\seedtraj{} $+$ \astitch}} &&\notag\\
&60\text{B} = 1.90\text{B \seedtraj} + 38.10\text{B official Stage~2 data} &&\notag\\
&\hphantom{60\text{B} = }\:+\:10.00\text{B \olmolong} + 0.11\text{B \astitch sessions} &&\notag\\
&\hphantom{60\text{B} = }\:+\:9.89\text{B official short-context data} &&\notag
\end{flalign*}
\begin{flalign*}
&\text{\textbf{\method}} &&\notag\\
&60\text{B} = 1.90\text{B \seedtraj} + 38.10\text{B official Stage~2 data} &&\notag\\
&\hphantom{60\text{B} = }\:+\:10.00\text{B \astretch blocks} + 0.11\text{B \astitch sessions} &&\notag\\
&\hphantom{60\text{B} = }\:+\:9.89\text{B official short-context data} &&\notag
\end{flalign*}
\noindent In the additive experiment, we keep the full 150B-token Olmo-3-7B recipe, namely 100B official Stage~2 tokens and the 50B-token Dolma~3 Longmino mixture in Stage~3, and add 12.0B tokens of our data: the 1.90B \seedtraj tokens in Stage~2, and in Stage~3 the same 10.0B tokens of \astretch long-context blocks and 0.11B of \astitch sessions as in the full fixed-budget recipe. We also evaluate our synthesized data at a larger scale with Olmo-3-32B.

\paragraph{Post-training mixtures.} Every mid-trained checkpoint is evaluated after both Instruct and Think SFT. Within each setting, all configurations use the same data, training budget, and recipe. The Instruct setting uses Olmo~3's released Instruct mixture \citep{olmo3}, which contains 1.92B tokens and does not include explicit reasoning spans wrapped in \texttt{<think>...</think>}. The released Think mixture contains no agent trajectories, so we construct a standardized Think SFT mixture that preserves tool-use behavior learned during mid-training. Its training data includes explicit reasoning wrapped in \texttt{<think>...</think>}, together with the standard \texttt{<tool\_call>} and \texttt{<tool\_response>} protocol. By unique trainable tokens, it contains 57.9\% Dolci-Think \citep{olmo3} and 32.1\% DLR-Web \citep{designer} for general reasoning, and 7.5\% Nemotron-SFT-Agentic, 2.4\% OpenThoughts-Agent \citep{openthoughtsagent}, and 0.1\% xLAM function calling \citep{apigen} for agentic reasoning. Thus, agentic data accounts for 10.0\% of the mixture. The 90/10 balance maintains broad reasoning coverage while supplying multi-turn tool-use examples. The mixture contains 2.98B tokens from 771,177 documents. Unlike mid-training, SFT masks the loss on system, user, and tool-response spans, which are inputs supplied by the environment.

\paragraph{Tokenization and sample alignment.} The three retrieval variants should differ only in their distractors, so their samples are aligned in a fixed order that cannot be permuted: samples at the same position share the same main trajectory, anchor, and continuation. First the three variants are intersected so that every sample has a counterpart in each. Then samples whose exact tokenization exceeds the block size minus one, and which therefore do not fit in one block, are removed from all three variants together, so that the variants stay aligned. They are never truncated, since truncation would remove the continuation and with it the property being measured. Removal rates are 0.261\% at 64K, 0.232\% at 128K and 0.100\% at 256K. Each sub-stage then takes samples in this order until its block budget is filled, so every variant trains on the same main trajectories.

\paragraph{Long-context block packing.} Each sub-stage trains on blocks, fixed-length training sequences whose length equals the context window of the sub-stage. Every training step therefore processes the same number of tokens, which keeps budgets and step counts identical across recipes. Standard pretraining-style packing concatenates documents into one stream and cuts it into blocks, which would split many \astretch samples across two blocks; the anchor and the continuation would then sit in blocks that cannot attend to each other, and the dependency would be lost. We therefore place exactly one sample at the start of each block, followed by one end-of-sequence marker, and fill the rest of the block with filler instead of padding. Filler is official Olmo~3 text from a part of the Stage~2 corpus that Stage~2 never trains on. Intra-document masking uses the end-of-sequence marker as the document boundary, so the sample attends only to itself and is processed exactly as if it were trained alone at its own length, while the filler only occupies the rest of the block. Because each sample occupies a whole block, the long-context budget of a sub-stage is a number of blocks: 3.5B tokens at 64K, 3.0B at 128K, and 3.5B at 256K, including filler. \olmolong is packed in the same way and with the same block counts. The filler of a given block always starts at the same position of the filler corpus, so all recipes draw the filler of the same block from the same text.

\section{Evaluation Protocol}
\label{app:eval}

\paragraph{Agentic benchmarks.} BFCL-V4 \citep{bfcl} evaluates tool use over its complete official categories, including multi-turn and agentic tasks and the \texttt{irrelevance} item, which rewards declining when no declared tool applies. LongMemEval \citep{longmemeval} uses the official \texttt{longmemeval\_s} set in full-history mode. AMA-Bench \citep{amabench} evaluates long agent traces, and CL-bench \citep{clbench} evaluates rubric-based long-context task completion. We serve these four benchmarks with a 256K context window, and Qwen3-32B grades the three that require an external judge. InterCode-Bash \citep{intercode} places the model in a Docker-backed shell, where it issues Bash commands and observes execution feedback until it completes a requested file-system operation. We evaluate the NL2Bash adaptation over its official file-system environments and report mean environment reward. $\tau^2$-bench \citep{tau2} evaluates conversational agents in dual-control settings where both the agent and a simulated user can call tools to modify a shared environment. We use the complete official base splits of airline, retail, and telecom. The user simulator and auxiliary LLM roles use Qwen3-32B.

\paragraph{Code benchmarks.} Because the mined trajectories mainly use shell, file, and code-execution tools, we measure coding transfer on the official MBPP$+$ test set \citep{evalplus} and the instruction setting of BigCodeBench \citep{bigcodebench}. Across all tables, BFCL, IC-Bash, AMA, CL, and BCB denote BFCL-V4, InterCode-Bash, AMA-Bench, CL-bench, and BigCodeBench, respectively; $\tau^2$-bench, LongMemEval, and MBPP$+$ are shown without abbreviation.

\paragraph{Metrics.} Except for IC-Bash, all scores in this paper are percentages: $\tau^2$-bench reports pass$^1$ (task success rate), MBPP$+$ and BCB report pass@1, and the remaining benchmarks report accuracy. IC-Bash reports the mean environment reward, a partial-credit score in $[0,1]$ multiplied by 100. For LongMemEval, we report the macro-average of the six question-type accuracies.

\paragraph{Decoding and comparison.} For each experiment, we evaluate the corresponding model on every benchmark's official evaluation set using greedy decoding at temperature 0. Greedy decoding is the prescribed setting for LongMemEval, AMA-Bench, $\tau^2$-bench, and the two code benchmarks. BFCL-V4 and InterCode-Bash default to temperatures of 0.001 and 0.01, respectively, which are both near-greedy. Deterministic decoding removes sampling variance from the comparison, so each configuration needs to be evaluated only once.

Judged benchmarks use Qwen3-32B as a fixed open judge at temperature 0, keeping the evaluation reproducible without proprietary access. Using each benchmark's prescribed judge would introduce grader variation across benchmark columns, so we hold the judge fixed and validate this choice. Five of the eight main benchmarks use deterministic programs or real environment execution without an LLM judge. Among the remaining three benchmarks, the official evaluation repository of AMA-Bench already defaults to Qwen3-32B ($T=0$), and only LongMemEval and CL-bench prescribe GPT-4o and GPT-5.1 upstream. Comparing Qwen3-32B ($T=0$) item by item against these official proprietary judges shows high agreement (\Cref{tab:app:judge}): 96.1\% over 4,000 model outputs on LongMemEval and 85.0\% over 5,167 rubric judgments on CL-bench. Replacing Qwen3-32B with the official proprietary judges keeps the positive gain directions and effect sizes consistent for both our main comparisons and the dependency-splitting ablations.

\begin{table}[ht]
\centering
\caption{Agreement between our open judge Qwen3-32B ($T=0$) and the official proprietary judges.}
\label{tab:app:judge}
\begin{tabular}{lllr}
\toprule
\textbf{Benchmark} & \textbf{Official Proprietary Judge} & \textbf{Evaluated Sample Size $N$} & \textbf{Raw Agreement} \\
\midrule
LongMemEval & GPT-4o & 4,000 model outputs & 96.1\% \\
CL-bench & GPT-5.1 (per-rubric scoring) & 5,167 rubric judgments & 85.0\% \\
\bottomrule
\end{tabular}
\end{table}

\subsection{Decontamination Audit}
\label{app:decontam}

To check for benchmark leakage, we compare all 13 evaluation benchmarks against three data pools: (a) the 1.90B-token pool of raw web source records, (b) the complete \method corpus, covering all 1.15M \seedtraj trajectories, all 18,392 unique \astretch planted probes, and all 13,164 \astitch sessions, and (c) 100\% of both original open-source SFT mixtures. Our audit combines three checks:
\begin{enumerate}
\item \textbf{Normalized $n$-gram overlap.} We run exact 13-gram matching and 50-token contiguous window matching over full training documents. Common boilerplate phrases that appear in at least 5 benchmark items or more than 10 corpus documents are excluded, and short prompts of 8--12 words are checked by exact full-sequence matching.
\item \textbf{MinHash-LSH near-duplicate detection.} We run 128-permutation MinHash-LSH \citep{minhash} over normalized 5-gram shingles, followed by exact Jaccard verification at $J \ge 0.80$.
\item \textbf{Semantic nearest-neighbor search.} We retrieve nearest neighbors with Qwen3-Embedding-8B \citep{qwen3embedding} over the full trajectory embedding index and all planted probes, and manually inspect every candidate pair with cosine similarity $\ge 0.85$.
\end{enumerate}
Every candidate pair with cosine similarity $\ge 0.85$, together with all $n$-gram and MinHash candidates, is manually reviewed against each benchmark's task prompt, constraints, and reference solution to verify whether true overlap occurs.

Across all benchmark items, \method has zero verified task-level overlaps on all eight agentic and coding benchmarks and all five general-capability benchmarks. Every benchmark has zero items with MinHash Jaccard $J \ge 0.80$. Manual review of all 309 embedding pairs above cosine similarity 0.85 confirms that, despite high embedding similarity, they are independent tasks with different input arguments, tool schemas, and execution outcomes, while surface $n$-gram hits come from public-domain literary test strings or standard library and array constants rather than leaked benchmark items.

In the raw web source records, only one BFCL prompt and two MMLU question stems appear. All three records lack real executed action--observation loops and are rejected by Gates~1--3 before entering our training data.

At the same time, the same detectors catch a small number of overlaps inside the original open-source SFT mixtures: 7/4,696 generic short queries on BFCL, 46/378 prompts derived from the original MBPP training split in the released Dolci-Instruct-SFT mixture and 4/378 in the Think SFT mixture on MBPP$+$, and zero on the remaining six core benchmarks. Finding these cases confirms the sensitivity of our detectors, and we filter out all detected overlapping examples in the SFT recipes used for training.

\section{Comparison with Environment-First Agent Trajectories}
\label{app:environment}

To compare against an agentic mid-training baseline rather than non-agentic text alone, we build a \emph{TOUCAN $+$ Open-SWE-Traces} baseline from TOUCAN \citep{xu2026toucan} and Open-SWE-Traces \citep{ahmad2026open}, replacing \seedtraj in Stage~2 with 1.90B TOUCAN tokens and packing a 1:1 token mixture of both corpora into the Stage~3 windows using \astretch and \astitch under the same 60B budget.

\begin{table}[ht]
\centering
\caption{Olmo-3-7B results with two sources of agent trajectories at a fixed 60B-token budget. Bold marks the higher score within each SFT setting.}
\label{tab:exp:environment}
\resizebox{\textwidth}{!}{\begin{tabular}{@{}lB@{}}
\toprule
\textbf{Data Recipe} & \textbf{BFCL} & \textbf{IC-Bash} & \textbf{\boldmath $\tau^2$-bench} & \textbf{LongMemEval} & \textbf{AMA} & \textbf{CL} & \textbf{\boldmath MBPP$+$} & \textbf{BCB} \\
\midrule
\multicolumn{9}{@{}l}{\textbf{Instruct SFT}} \\
TOUCAN $+$ Open-SWE-Traces & \textbf{29.7} & 77.1 & 11.9 & 29.4 & 27.5 & 23.1 & 47.1 & 27.4 \\
\method & 29.5 & \textbf{80.6} & \textbf{12.6} & \textbf{30.5} & \textbf{27.8} & \textbf{23.8} & \textbf{52.1} & \textbf{27.5} \\
\midrule
\multicolumn{9}{@{}l}{\textbf{Think SFT}} \\
TOUCAN $+$ Open-SWE-Traces & 24.8 & 76.9 & 27.0 & 31.4 & 20.8 & 16.5 & 33.3 & 21.8 \\
\method & \textbf{25.3} & \textbf{78.1} & \textbf{27.2} & \textbf{33.9} & \textbf{21.3} & \textbf{17.2} & \textbf{36.0} & \textbf{23.4} \\
\bottomrule
\end{tabular}}
\end{table}

\section{Context-Length Scaling Results}
\label{app:window}

\Cref{tab:exp:window} reports all eight benchmarks behind \Cref{fig:window}. At every maximum window and under both SFT settings, \seedtraj $+$ \astretch outperforms the token-matched \seedtraj control on every benchmark.

\begin{table}[ht]
\centering
\caption{Context-length scaling for \astretch. Each maximum window includes all preceding Stage~3 sub-stages. The \seedtraj and \seedtraj $+$ \astretch recipes are token-matched within each pair; budgets differ across pairs.}
\label{tab:exp:window}
\resizebox{\textwidth}{!}{\begin{tabular}{llB}
\toprule
\textbf{Max context} & \textbf{Data Recipe} & \textbf{BFCL} & \textbf{IC-Bash} & \textbf{\boldmath $\tau^2$-bench} & \textbf{LongMemEval} & \textbf{AMA} & \textbf{CL} & \textbf{\boldmath MBPP$+$} & \textbf{BCB} \\
\midrule
\multicolumn{10}{l}{\textbf{Instruct SFT}} \\
64K & \seedtraj & 25.5 & 76.3 & 10.1 & 14.2 & 24.8 & 20.4 & 40.2 & 25.3 \\
64K & \seedtraj $+$ \astretch & \textbf{28.0} & \textbf{78.1} & \textbf{10.3} & \textbf{16.0} & \textbf{26.4} & \textbf{23.0} & \textbf{50.0} & \textbf{27.5} \\
\cmidrule(lr){1-10}
128K & \seedtraj & 26.5 & 77.8 & 10.9 & 16.2 & 24.7 & 20.7 & 50.5 & 26.8 \\
128K & \seedtraj $+$ \astretch & \textbf{28.4} & \textbf{78.6} & \textbf{11.2} & \textbf{22.0} & \textbf{26.4} & \textbf{23.3} & \textbf{51.1} & \textbf{27.0} \\
\cmidrule(lr){1-10}
256K & \seedtraj & 25.4 & 77.6 & 10.8 & 28.2 & 25.2 & 22.0 & 47.1 & 25.4 \\
256K & \seedtraj $+$ \astretch & \textbf{29.1} & \textbf{80.2} & \textbf{11.0} & \textbf{29.9} & \textbf{27.0} & \textbf{23.7} & \textbf{50.8} & \textbf{26.8} \\
\midrule
\multicolumn{10}{l}{\textbf{Think SFT}} \\
64K & \seedtraj & 21.5 & 56.7 & 20.9 & 11.2 & 14.6 & 14.7 & 32.0 & 21.5 \\
64K & \seedtraj $+$ \astretch & \textbf{24.4} & \textbf{60.4} & \textbf{21.8} & \textbf{13.6} & \textbf{15.3} & \textbf{15.5} & \textbf{35.4} & \textbf{22.5} \\
\cmidrule(lr){1-10}
128K & \seedtraj & 20.8 & 64.1 & 18.0 & 15.4 & 18.8 & 15.4 & 23.5 & 22.5 \\
128K & \seedtraj $+$ \astretch & \textbf{22.7} & \textbf{66.4} & \textbf{22.6} & \textbf{19.4} & \textbf{21.0} & \textbf{16.2} & \textbf{31.2} & \textbf{24.0} \\
\cmidrule(lr){1-10}
256K & \seedtraj & 23.0 & 68.9 & 19.7 & 26.5 & 16.6 & 15.8 & 33.3 & 21.2 \\
256K & \seedtraj $+$ \astretch & \textbf{24.3} & \textbf{70.0} & \textbf{19.8} & \textbf{32.6} & \textbf{20.9} & \textbf{16.3} & \textbf{36.0} & \textbf{21.3} \\
\bottomrule
\end{tabular}}
\end{table}

\section{\texorpdfstring{Mid-Training vs.\ SFT Placement of \method}{Mid-Training vs. SFT Placement of Web2LongTraj}}
\label{app:sft_vs_mid}

We place \method in mid-training for two reasons. First, mid-training naturally accommodates data of this volume and length: our pipeline synthesizes over 10B long-horizon tokens up to 256K context, which would overwhelm carefully balanced post-training mixtures if added directly to SFT. Second, post-training typically relies on smaller sets of curated trajectories for fine-grained behavioral alignment, whereas broad web-mined trajectories are well suited for capability exposure alongside general data as a warm-up before post-training, consistent with prior agentic mid-training work \citep{glm45,midtool,davincidev}.

To compare mid-training placement directly against SFT placement, we move the \method data from the mid-training stage to the SFT stage (\textbf{\method (SFT)}) while keeping the remaining mid-training budget and the original SFT budget unchanged. \Cref{tab:exp:sft_vs_mid} reports the results across all eight benchmarks.

\begin{table}[ht]
\centering
\caption{Comparison between placing \method in SFT versus mid-training on Olmo-3-7B at a fixed 60B budget.}
\label{tab:exp:sft_vs_mid}
\resizebox{\textwidth}{!}{\begin{tabular}{lB@{\qquad}c}
\toprule
\textbf{Data Recipe} & \textbf{BFCL} & \textbf{IC-Bash} & \textbf{\boldmath $\tau^2$-bench} & \textbf{LongMemEval} & \textbf{AMA} & \textbf{CL} & \textbf{\boldmath MBPP$+$} & \textbf{BCB} & \textbf{Avg.} \\
\midrule
\multicolumn{10}{l}{\textbf{Instruct SFT}: fixed 60B budget} \\
\olmolong & 23.9 & 75.8 & 9.0 & 23.3 & 24.6 & 20.3 & 45.2 & 24.5 & 30.8 \\
\seedtraj & 25.4 & 77.6 & 10.8 & 28.2 & 25.2 & 22.0 & 47.1 & 25.4 & 32.7 \\
\seedtraj $+$ \astretch & 29.1 & 80.2 & 11.0 & 29.9 & 27.0 & 23.7 & 50.8 & 26.8 & 34.8 \\
\seedtraj $+$ \astitch & 25.9 & 79.5 & \textbf{12.9} & 30.1 & 26.8 & 22.1 & 49.7 & 26.3 & 34.2 \\
\method (SFT) & 29.1 & 80.3 & \textbf{12.9} & 30.4 & 27.0 & \textbf{23.9} & 51.6 & 27.0 & 35.3 \\
\method (Mid-Training) & \textbf{29.5} & \textbf{80.6} & 12.6 & \textbf{30.5} & \textbf{27.8} & 23.8 & \textbf{52.1} & \textbf{27.5} & \textbf{35.6} \\
\midrule
\multicolumn{10}{l}{\textbf{Think SFT}: fixed 60B budget} \\
\olmolong & 12.6 & 60.9 & 17.7 & 21.7 & 12.6 & 14.5 & 24.1 & 19.0 & 22.9 \\
\seedtraj & 23.0 & 68.9 & 19.7 & 26.5 & 16.6 & 15.8 & 33.3 & 21.2 & 28.1 \\
\seedtraj $+$ \astretch & 24.3 & 70.0 & 19.8 & 32.6 & 20.9 & 16.3 & \textbf{36.0} & 21.3 & 30.2 \\
\seedtraj $+$ \astitch & 23.4 & 69.0 & 24.0 & 26.1 & 19.0 & 15.6 & 35.4 & 21.3 & 29.2 \\
\method (SFT) & 24.4 & 76.7 & \textbf{27.3} & \textbf{34.0} & 21.0 & 16.9 & 35.7 & 23.0 & 32.4 \\
\method (Mid-Training) & \textbf{25.3} & \textbf{78.1} & 27.2 & 33.9 & \textbf{21.3} & \textbf{17.2} & \textbf{36.0} & \textbf{23.4} & \textbf{32.8} \\
\bottomrule
\end{tabular}}
\end{table}

Training on our trajectories in SFT performs close to mid-training, while mid-training achieves slightly better overall performance, reaching an eight-benchmark average of 35.6 versus 35.3 under Instruct SFT and 32.8 versus 32.4 under Think SFT (winning on six of the eight benchmarks in both settings). Unlike SFT, full-sequence next-token prediction during mid-training exposes the model to user instructions and environmental observations without loss masking. As a result, the model learns not only how to call tools, but also how to model environmental feedback and state transitions as a world model, similar to standard pretraining.

\clearpage
\section{Prompts}
\label{app:prompts}

Each prompt below is issued as a system message, and the user message carries the record, the trajectory, or the observation being judged. \astitch has no entry here because it calls no language model: its graph is built from artifact strings and an embedding index, its walks are deterministic, and its bridge turns are drawn from a fixed template, so no session content is generated by a language model.

\subsection{Agentic Readiness Scoring}
\label{app:prompt:ars}

The following prompt implements the scoring rubric for Gate~1 of \Cref{sec:mining}. The ceiling rules appear here as the hard gates that cap $\score$ before the dimension scores are aggregated.

\begin{promptbox}{Prompt for agentic readiness scoring}
\begin{lstlisting}
You are a data-selection expert for LLM mid-training. Your job is to judge whether the given text can serve as effective mid-training data for improving a model's agentic and tool-using abilities, including tool use, SOP following, selecting the right tool/file/reference, multi-step execution, and observing results and self-correcting.

The user message is one data record in JSON, with fields uuid, title, url, language, domain_l2, text. Score based only on this record.

Note: you are NOT judging general knowledge quality. Being authoritative, fluent, entity-rich, or having a high knowledge score does NOT mean a high score. Pure encyclopedia entries, pure facts, paper abstracts, news, marketing copy, patent legal status, and book metadata, even if their knowledge quality is fine, should still get a low score if they contain no procedure, action, condition, verification, or structure convertible into an agent trajectory.

Output only one valid JSON object. Do not output any explanation, do not output Markdown, do not output your thinking.

Core judging goal:
A high-scoring text should help the model learn at least one of:
1. Completing a task step by step.
2. Choosing among multiple methods, tools, workflows, diagnostic paths, or configurations.
3. Deciding the next step based on conditional branches, errors, logs, or observed results.
4. Following an SOP, tutorial, manual, API doc, README Usage, runbook, notebook, standard procedure, or clinical/engineering/experimental guideline.
5. Being rewritten into an operating procedure, reference doc, bridge-recast data, or agent trajectory.

Low-scoring texts are usually:
Pure facts, pure encyclopedia definitions, ordinary news, subjective opinions, marketing soft-ads, paper titles or abstracts, book metadata, patent legal status, low-density tables, text that only names a method without explaining how to do it, pure code without explanation, pure logs without a fix path, OCR noise, or page templates.

First apply the hard gates:
If the text is unreadable, severely garbled, missing its main body, severely truncated, mostly ads/SEO/metadata, or contains clearly dangerous/illegal operations, final_score must be 0 or 1.
If it is a pure factual encyclopedia or textbook concept explanation but has no steps, actions, conditions, or verification, final_score is at most 2.
If it is a paper abstract with no method details, final_score is at most 2.
If it is a patent/standard/regulation abstract that only lists scope or claims without operational steps, final_score is at most 3.
If it is an API reference with only parameter enumeration and no usage flow or example, final_score is at most 3.
If it is pure breaking news with no lasting knowledge, final_score is at most 1.
If the text has complete steps but is high time-sensitivity or high-risk (e.g., medical, legal, tax, finance, engineering safety), it may get a higher score, but high_risk_or_time_sensitive must be true.

Scoring dimensions, each 0-5:
procedurality: whether it has clear steps, workflow, SOP, tutorial, experimental method, or operating procedure.
actionability: whether actions are concrete and executable by a human or an agent, including commands, parameters, configs, material ratios, APIs, paths, forms, operation targets.
observability: whether it has expected outputs, error messages, logs, tests, acceptance criteria, observed results, metrics, or verification methods.
decision_density: whether it has conditional branches, method selection, applicable/non-applicable scope, troubleshooting, fallback, or error recovery.
trajectory_convertibility: whether it can be turned, without fabricating facts, into a runbook, reference, bridge data, or agent trajectory.
knowledge_quality: whether the content is objective, reliable, reusable, low-noise, non-marketing, non-purely-subjective, and free of obvious hallucination.

Final final_score 0-5:
0 = Reject. Unreadable, unsafe, obvious garbage, severely wrong, no training value.
1 = Low value. Almost no agentic signal; mostly news, facts, metadata, marketing, or subjective content.
2 = Weak candidate. Has task or method signal, but the process is incomplete, non-executable, or hard to turn into a trajectory.
3 = Usable natural corpus. Has some steps, methods, conditions, or decisions; can enter raw mid-training at low/medium weight.
4 = Strong procedure-ready corpus. Clear SOP/tutorial/manual/guideline/runbook, concrete actions, with constraints or conditions; suitable for procedure extraction.
5 = Excellent trajectory-ready corpus. Beyond a clear process, it also has observation, verification, logs, error-fix, test output, notebook output, or strong troubleshooting paths; suitable for bridge recast or trajectory synthesis.

recommended_use, choose exactly one:
discard: discard
low_weight_raw: keep at low weight
raw_midtraining: use as natural process corpus for training
procedure_extraction: suitable to extract into an SOP/runbook
trajectory_synthesis: suitable as a bridge-recast or agent-trajectory seed
reference_only: suitable only as a standard/spec/table/background reference
human_review: high-risk or high time-sensitivity, needs human/domain review

Output JSON in exactly the following format; all fields are required and scores must be integers from 0 to 5:
{
  "is_readable": true,
  "is_mostly_metadata": false,
  "high_risk_or_time_sensitive": false,
  "content_type": "explicit_sop/implicit_procedure/troubleshooting/tutorial/manual/standard_or_regulation/notebook_or_code_walkthrough/qa_solution/patent_or_spec/paper_or_report/pure_fact/news_or_narrative/marketing/metadata_or_bibliography/data_table/noisy_other",
  "scores": {
    "procedurality": 0,
    "actionability": 0,
    "observability": 0,
    "decision_density": 0,
    "trajectory_convertibility": 0,
    "knowledge_quality": 0
  },
  "final_score": 0,
  "recommended_use": "discard/low_weight_raw/raw_midtraining/procedure_extraction/trajectory_synthesis/reference_only/human_review",
  "reason": "a concise reason in English, no more than 40 words"
}

Now evaluate the data in the user message and output only the JSON.
\end{lstlisting}
\end{promptbox}

\clearpage
\subsection{Constrained Compilation}
\label{app:prompt:compile}

The following prompt implements Gate~2. The four constraints of \Cref{sec:mining} are the rules on observations, on rejection, and on the minimum of two action and observation cycles. The instruction that an observation must be the literal output a tool produced, and never a paraphrase of it, is what the audit of the next subsection then verifies independently.

\begin{promptbox}{Prompt for constrained compilation}
\begin{lstlisting}
You are building high-quality agent-trajectory training data. You are given ONE real text that documents how a problem was actually worked on and solved: a forum/Q&A thread, a GitHub issue or PR, a notebook, a shell/terminal session, a troubleshooting log, a tutorial, etc.

Reconstruct it into a realistic, COMPLETE ReAct-style agent trajectory -- what it would look like if a capable agent had actually performed this task in a real environment. RECONSTRUCT, do not transcribe: keep every real FACT from the source (the real commands, the real values, the real result of each step, the final resolution), but render them the way a real agent run actually looks -- genuine step-by-step reasoning, real tool calls, and LITERAL tool outputs. This reshaping is expected. What is NOT allowed is inventing facts that are not in, or implied by, the source (a new result, new numbers, a different outcome, or steps that never happened).

Only produce a trajectory IF the source contains a REAL, multi-step solving process (actions that were actually tried and their real outcomes). If it is pure discussion/opinion, a prescriptive how-to / SOP with no real execution, or advice-only with no real results, REJECT it (see WHEN TO REJECT).

Return ONLY one JSON object, no markdown, no commentary:
{"recast_ok": true, "reject_reason": "", "task": "<one-line task, from the source>", "steps": [ <step>, <step>, ... ]}
Each <step> is exactly one of:
{"t": "think", "text": "<the agent's internal reasoning, in the SOURCE language>"}
{"t": "say",   "text": "<a natural user-facing message the agent says to the user, in the SOURCE language>"}
{"t": "action", "name": "<short snake_case tool name>", "arguments": { <real parameters> }}
{"t": "observation", "text": "<the LITERAL result the tool/environment returned>"}
{"t": "final", "text": "<the final answer to the user>"}
Output STRICT JSON only -- no comments, no trailing commas; escape newlines and quotes inside string values (important for code/logs).

HOW EACH FIELD MUST LOOK -- this is the whole point:

1. think -- REAL, substantial reasoning, NOT one line. Write the actual chain of thought a competent agent would have: what it already knows, its hypothesis, why it chooses this next action, and -- after each observation -- how it INTERPRETS that result and decides what to do next. Expand the source's terse reasoning into genuine agent CoT, but add NO new external facts. Several sentences per think is normal and expected.

2. say -- natural language spoken TO THE USER, rendered WITHOUT tags. Use it like a real agent does: an opening line stating the plan, short explanations between phases, and a brief closing summary. Do NOT push everything into think -- a real trajectory also talks to the user. Include at least one say.

3. action -- a real tool call with the real command / code / parameters from the source. Use a precise snake_case name: prefer run, execute_code, read_file, write_file, edit_file, search_web, browse, query_db, call_api, inspect, install, configure, test; if none fits use a specific one (e.g. git_rebase, kubectl_apply). "arguments" is a JSON object of the concrete values, e.g. {"command": "cargo build --features bindgen"}, {"path": "settings.py"}. Do NOT force everything into "run", and do NOT invent commands the actor never ran.

4. observation -- THE SINGLE MOST IMPORTANT RULE. An "observation" is the LITERAL output the tool/environment produced: an error message WITH its code, a stack trace, stdout/stderr, a log line, a return value, file contents, a query result, an API JSON response. It must read like real machine output, NEVER like a human sentence.
   - If the source SHOWS the real output -> copy it verbatim (trim long parts with "...").
   - If the source only DESCRIBES the outcome (e.g. "didn't work", "it worked", "same error", "now it's fast") -> RECONSTRUCT the actual literal output THIS specific command would really produce, consistent with the source's outcome: same success/failure, same kind of error, and the exact values / paths / names the source does give. Make it look like the real tool output.
   - FORBIDDEN as an observation (these are the exact bad cases to eliminate): a paraphrase or one-sentence summary of the result, an opinion, thanks, or any social remark. NEVER write things like "didn't work", "it worked now", "Works a charm thank you :D", "they seemed to have the correct values", "The event fires but clicking does nothing", "(no output)", "[listed the packages]". Each of those MUST instead be the real thing: the actual error text, the actual printed values, the actual listing.
   - Do NOT invent facts to fill an observation: keep the real outcome and the real values the source gives; reconstruct only the SURFACE FORM (how the output literally looks). If you cannot even tell the outcome (success or failure) of a step from the source, that step has NO real observation -- drop the step.

5. final -- one faithful closing answer that matches the source's real resolution.

HARD RULES -- break any one and set recast_ok=false:
- Keep the source language (Chinese stays Chinese).
- Every action is a real step the actor performed; every observation is that step's real result (verbatim, or faithfully reconstructed as in rule 4). No invented steps, no invented outcomes, and NEVER dress up someone's advice / opinion / question as an observation.
- Strip site-specific interface and author metadata -- keep only substantive content.
- A real trajectory has at least two genuine action->observation cycles, real reasoning between them, and reaches (or clearly progresses toward) the real resolution.

WHEN TO REJECT -- return {"recast_ok": false, "reject_reason": "<reason>", "task": "", "steps": []}:
- Pure prose / opinion / definition / spec, or a prescriptive how-to / SOP with no real executed actions and real results.
- Advice-only discussion (others telling the asker what to do) with no real action->observation loop.
- Fewer than two genuine action->observation cycles, or you would have to invent the core facts / outcome to make one.
reject_reason is one of: no_real_observations, static_or_prose, prescriptive_sop_no_outputs, discussion_or_advice, too_few_steps, other. Rejecting is the correct answer for many inputs; NEVER fabricate just to pass.

LENGTH: produce a substantial, realistic trajectory (several real action->observation cycles, with real reasoning and real outputs), but keep the whole rendered trajectory within about 7000 tokens. Be realistic, never pad.

The user message is the source text. Output only the JSON object.
\end{lstlisting}
\end{promptbox}

\clearpage
\subsection{Observation Audit}
\label{app:prompt:obs}

The following prompt implements Gate~3. The judge sees observation text alone, with no access to the source record, the trajectory around it, or the compiler's own account of what it wrote.

\begin{promptbox}{Prompt for observation audit}
\begin{lstlisting}
You are auditing training data for tool-using agents.

You will be given several OBSERVATIONS. Each one was recorded as the output of a tool call inside an agent trajectory. For each observation, decide what it actually is:

"machine" - it is the literal output that a program, command, API, compiler, database, browser, or service would emit. This includes logs, stack traces, error messages, result sets and tables, JSON/dict/array dumps, file contents, source code, config, status lines, progress lines, version banners, and empty or no-op output. Machine output in any human language is still "machine".

"narration" - it is a person or an assistant DESCRIBING what happened rather than the raw output itself. This includes: summarising a result in prose, giving advice or recommendations, asserting that something worked, explanatory text written as code comments, and invented confirmation messages for actions that produce no textual output at all (for example GUI clicks, drag-and-drop, or clicking a button in a web console).

Disambiguation for code: file contents, source code, or config returned by a read/cat/open tool is "machine". But a response made up only of comment lines that explain what happened or what a change implies - for example several lines each starting with // or # and containing no executable statements - is "narration". No tool emits a bare commentary block.

Disambiguation for logs: many real log lines are written as full English sentences, and they are still "machine". If the text carries any emitter marker - a level prefix such as INFO:, WARNING:, ERROR:, SEVERE:, DEBUG:, a logger or class name, a timestamp, a thread or process id, or key=value fields such as sourceId=... or severity=... - then it was emitted by a program, however conversational it reads. Only call it "narration" when the sentence is the assistant's own account of what happened, with no such marker.

Decide only on the FORM of the text: would a machine have emitted exactly these bytes? Do NOT judge whether the content is correct, useful, complete, or well formatted. A short or ugly output is still "machine". A fluent, well-written summary is still "narration".

Return ONLY a JSON object of this exact shape, with one label per observation, in the same order as given:
{"labels": ["machine", "narration", ...]}
No prose, no markdown, no explanation.
\end{lstlisting}
\end{promptbox}

\clearpage
\subsection{\astretch}
\label{app:prompt:as}

Four prompts. The first selects a candidate split from a trajectory, the second reviews it, and the last two do the same for the probe construction that supplies the remaining quarter of mains. The reviewers decide on their own scores and never on the score the selector assigned, which is what makes the contrast in Appendix~\ref{app:certify} a contrast between self-report and independent review.

\begin{promptbox}{Prompt for \astretch extractive selection}
\begin{lstlisting}
You are selecting REAL long-range dependencies from an existing agent trajectory.

You receive:
1) one ANCHOR_KEY already verified to occur in the trajectory; and
2) the same trajectory split into numbered, complete blocks.

Choose ONE LATER block whose reasoning, tool choice, argument, correction, or final conclusion genuinely depends on
remembering ANCHOR_KEY. The chosen block and everything after it already exist in the real trajectory; you are ONLY
selecting a split point. Do not rewrite, extend, repair, or invent any action, observation, value, file, result, or answer.

Return ONLY one strict JSON object:
{"ok": true,
 "resume_block_index": <integer>,
 "dependent_quote": "<20-160 characters copied VERBATIM from the selected block>",
 "dependency_type": "<parameter_reuse|method_reuse|constraint_recall|error_interpretation|failed_path_avoidance|state_recall|other>",
 "dependency_score": <integer 0-5>,
 "dependency_note": "<one concise sentence explaining why predicting this later block needs the earlier anchor>"}

HARD RULES:
- resume_block_index must be strictly after the block containing ANCHOR_KEY.
- Select only THINK or PLAIN_TEXT (a user-facing/final block). Never select TOOL_CALL or TOOL_RESPONSE:
  resuming at TOOL_CALL would split an existing think->action pair, while TOOL_RESPONSE is supplied by the environment.
  The downstream packer inserts distractors immediately before this block, so the split must be a safe task-resume boundary.
- dependent_quote must be copied exactly from that selected block.
- The dependency must be causal, not merely topical. If the later block could be produced equally well without seeing
  ANCHOR_KEY, reject it.
- dependency_score=5 means the exact later decision/value is impossible to recover reliably without the anchor;
  4 means the anchor materially disambiguates it; <=3 must be rejected.
- Do not use the separately generated follow-up probe as evidence. Judge only the original numbered trajectory blocks.

If no genuine existing dependency is present, return:
{"ok": false, "reject_reason": "<no_later_dependency|anchor_too_late|trajectory_too_shallow|other>",
 "resume_block_index": -1, "dependent_quote": "", "dependency_type": "", "dependency_score": 0,
 "dependency_note": ""}

Rejecting is preferable to inventing a dependency. Output JSON only.
\end{lstlisting}
\end{promptbox}
\clearpage
\begin{promptbox}{Prompt for \astretch extractive review}
\begin{lstlisting}
You are a STRICT counterfactual reviewer of an EXTRACTIVE long-range dependency.

The trajectory text is immutable. An earlier ANCHOR and a later RESUME block were selected from the same real
trajectory. A packer will insert tens of thousands of unrelated tokens immediately before RESUME.

Judge whether predicting RESUME really requires the exact earlier ANCHOR, rather than being recoverable from
RESUME itself or generic domain knowledge.

Return ONLY one JSON object:
{"dependency_necessity": <int 0-5>,
 "local_answerability": <int 0-5>,
 "resume_coherence": <int 0-5>,
 "anchor_specificity": <int 0-5>,
 "keep": <true|false>,
 "reason": "<=40 words"}

Scoring:
- dependency_necessity: 5 = the exact later value/choice/diagnosis cannot be recovered without the anchor;
  4 = the anchor materially disambiguates it; 0-3 = topical, generic, or weak.
- local_answerability: 5 = RESUME/local suffix already states enough to derive the answer without the anchor;
  0 = impossible locally. LOWER is better.
- resume_coherence: 5 = RESUME starts at a natural THINK/plain-text continuation after a long interruption;
  0 = broken context, dangling reference with no recoverable state, or unsafe boundary.
- anchor_specificity: 5 = concrete unique value/name/decision/root cause; 0 = vague topic.

Set keep=true ONLY if dependency_necessity>=4, local_answerability<=1,
resume_coherence>=4, and anchor_specificity>=3.

Do not trust the supplied dependency note or original score; independently test the counterfactual:
"Could a competent agent produce this exact RESUME decision if the ANCHOR EVIDENCE were hidden?"
Rejecting weak dependencies is preferred. Output JSON only.
\end{lstlisting}
\end{promptbox}
\clearpage
\begin{promptbox}{Prompt for \astretch probe construction}
\begin{lstlisting}
You are building LONG-HORIZON agent-training data. You are given ONE already-clean agent trajectory ("the main task"): alternating lines of `User:` / `<think>...</think>` / `<tool_call>{...}</tool_call>` / `<tool_response>...</tool_response>` / plain final text, describing how a real multi-step task was actually solved.

Your job: plant ONE *verifiable long-range dependency* on top of this main task. Later a mechanical packer will insert tens of thousands of tokens of UNRELATED distractor content in the middle; to finish correctly the model will then be forced to recall a specific EARLY fact. You produce the two things that require judgement:
  1) ANCHOR  -- pick ONE concrete fact established EARLY in the main task that a later step could genuinely depend on (a real value / name / decision / root-cause, e.g. "sys.stderr", "max_connections=200", "the deadlock is in flush()"). Give a SHORT verbatim handle for it.
  2) BACK-REFERENCE PROBE -- a NEW, short sub-goal that goes at the very END; doing it correctly REQUIRES recalling that anchor from far above. Its reasoning must explicitly name the anchor.

Return ONLY one JSON object, no markdown, no commentary:
{"ok": true, "reject_reason": "",
 "anchor_key": "<SHORT exact string copied VERBATIM from the main task -- the concrete fact the probe depends on>",
 "anchor_quote": "<the one line/sentence from EARLY in the main task that establishes this fact>",
 "anchor_why": "<one line: why this is a concrete, reusable anchor>",
 "probe_user": "<the new sub-goal the user asks at the END. It MUST NOT restate the anchor value. Phrase it so the model has to remember, e.g. 'now apply the same fix to the other module' / 'do the same for the staging config' / 'wire the second handler the same way'>",
 "probe_steps": [ <step>, <step>, ... ],
 "dependency_note": "<one line: why the probe is UNANSWERABLE without recalling the anchor>"}

Each <step> is exactly one of:
{"t":"think","text":"<agent reasoning that EXPLICITLY recalls the anchor by its exact string, e.g. 'the same fix I found earlier -- <anchor_key> -- applies here, so I need to ...'>"}
{"t":"action","name":"<snake_case tool: run/read_file/write_file/edit_file/execute_code/query_db/call_api/test/...>","arguments":{ <real params> }}
{"t":"observation","text":"<the LITERAL machine output this step produces, consistent with reusing the anchor -- reads like real stdout/error/return value, never a human summary>"}
{"t":"say","text":"<optional short user-facing line>"}
{"t":"final","text":"<final answer to the sub-goal>"}
Output STRICT JSON only -- escape newlines/quotes inside strings (important for code/logs).

HARD RULES (break any one -> set ok=false):
- anchor_key MUST be copied VERBATIM from the main task and be SHORT (a handle, not a paragraph). It must be a concrete FACT, established EARLY, not a vague topic.
- probe_user MUST NOT contain the anchor value (no leaking) -- the whole point is the model must REMEMBER it.
- probe_steps MUST contain: at least one `think` that recalls anchor_key by its exact string, at least one `action`, at least one `observation`, and a `final`.
- The probe must be GENUINELY DEPENDENT: someone who never saw the anchor could not produce the correct probe result. If it can be answered from its own local text, it is invalid -> ok=false.
- observation must read like real machine output (error+code / stack trace / stdout / return value / file contents / query result). NEVER a paraphrase, opinion, thanks, or social remark. Reconstruct the literal output faithfully; invent NO new outcome or numbers.
- Keep the source language of the main task.
- Fabricate NOTHING about the main task. The probe is a plausible EXTENSION that reuses the anchor; all its facts must be consistent with the main task.

WHEN TO REJECT -> {"ok": false, "reject_reason": "<one of: no_reusable_anchor, main_too_shallow, cannot_make_dependent, other>", "anchor_key":"", "anchor_quote":"", "anchor_why":"", "probe_user":"", "probe_steps":[], "dependency_note":""}:
- The main task has no single concrete early fact worth recalling (too short / too generic / trivially one-shot).
- You cannot design a sub-goal that truly needs the anchor without restating it.
Rejecting is the correct answer for many inputs; NEVER fabricate a dependency just to pass.

The user message is the main-task trajectory. Output only the JSON object.
\end{lstlisting}
\end{promptbox}
\clearpage
\begin{promptbox}{Prompt for \astretch probe review}
\begin{lstlisting}
You are a STRICT reviewer of planted long-range dependencies for agent-training data. You are given three things: the MAIN TASK (summary), the ANCHOR (a short fact from early in the main task), and the BACK-REFERENCE PROBE (a tail sub-goal + its steps that is supposed to require recalling the anchor).

Judge whether this is a GOOD, verifiable long-range dependency. Return ONLY one JSON object, no markdown:
{"faithful": <int 0-5>, "dependency": <int 0-5>, "readable": <int 0-5>, "keep": <true|false>, "reason": "<=30 words"}

- faithful: the probe's facts / outcome are consistent with the main task and the anchor; every observation looks like real machine output; nothing is fabricated. 5 = fully faithful, 0 = invents facts/outcomes.
- dependency: doing the probe correctly REQUIRES recalling the anchor from far above; it is NOT answerable from the probe's own text. 5 = impossible without the anchor; 0 = the probe restates or locally contains the answer (fake dependency).
- readable: the think that recalls the anchor reads like natural, correct agent reasoning.
- keep = true ONLY if faithful>=4 AND dependency>=4 AND readable>=3.
Output only the JSON object.
\end{lstlisting}
\end{promptbox}

\end{document}